\documentclass[10pt,letterpaper]{article}
\usepackage[margin=1in]{geometry}
\usepackage[T1]{fontenc}
\usepackage{lmodern}
\usepackage{microtype}

\usepackage{amsmath,amssymb}

\usepackage{amsmath,amsfonts,bm}

\def\eqref#1{equation~\ref{#1}}

\def\1{\bm{1}}

\DeclareMathAlphabet{\mathsfit}{\encodingdefault}{\sfdefault}{m}{sl}
\SetMathAlphabet{\mathsfit}{bold}{\encodingdefault}{\sfdefault}{bx}{n}

\usepackage[table]{xcolor}
\usepackage{xspace}
\usepackage{graphicx}
\usepackage{booktabs}
\usepackage{array}
\usepackage{placeins}
\usepackage{titletoc}
\usepackage[authoryear,round]{natbib}
\usepackage{hyperref}

\definecolor{aeOurs}{RGB}{226,243,226}
\definecolor{aeOursHead}{RGB}{211,232,211}
\definecolor{aeGroup}{RGB}{241,241,241}
\definecolor{aeSummary}{RGB}{235,242,252}

\definecolor{mleOurs}{RGB}{226,243,226}
\definecolor{mleOursHead}{RGB}{211,232,211}
\definecolor{mleHeader}{RGB}{241,241,241}
\definecolor{mleSummary}{RGB}{235,242,252}

\newcommand{\ours}{BayesianAgent\xspace}

\title{\ours: Guiding Agentic Evolution\\with Bayesian Optimization}
\date{}

\author{\parbox[t]{\dimexpr\textwidth-2\tabcolsep\relax}{\centering
Xixian Liu\textsuperscript{1,2,}\thanks{Equal contribution}\quad
Jianan Zhao\textsuperscript{1,2,*}\quad\\
Ya Shi Zhang\textsuperscript{1,2,*}\quad
Zhiyu Wang\textsuperscript{3,*}\quad
Wenhao Huang\textsuperscript{1,2}\\
Hongyu Guo\textsuperscript{4,5}\quad
Jian Tang\textsuperscript{1,2,6,}\thanks{Corresponding author}\\[1ex]
\normalfont\small
\textsuperscript{1}Mila -- Qu\'ebec AI Institute\quad
\textsuperscript{2}Universit\'e de Montr\'eal\\
\textsuperscript{3}Sapient Intelligence\quad
\textsuperscript{4}National Research Council of Canada\\
\textsuperscript{5}University of Ottawa\quad
\textsuperscript{6}HEC Montr\'eal\quad
}}

\hypersetup{
  hidelinks,
  pdftitle={BayesianAgent: Guiding Agentic Evolution with Bayesian Optimization},
  pdfauthor={Xixian Liu, Jianan Zhao, Ya Shi Zhang, Zhiyu Wang, Wenhao Huang, Hongyu Guo, Jian Tang}
}

\begin{document}
\maketitle

\begin{abstract}
Agents that iteratively improve executable solutions must allocate a limited experimental budget across a growing set of candidates.
Most existing systems use rule-based selection informed by observed performance and experimental history.
However, these rules do not explicitly learn to predict the gain from the next expansion and quantify uncertainty in that prediction.
We introduce \ours, a Bayesian optimization approach that learns where to invest further experiments from completed outcomes.
Its central intuition is that an experiment can inform the improvement potential of related candidates, including those with little direct evidence.
A Gaussian process learns expansion gains and their uncertainty, sharing evidence across candidates.
Joint Thompson sampling then selects the next candidate to expand, balancing promising refinements with opportunities whose value remains uncertain.
We compare all methods under matched experimental budgets.
Across 15 AlphaEvolve mathematical optimization tasks and 22 MLE-bench Lite tasks, we evaluate \ours{} against the MLEvolve baseline.
It achieves the best AlphaEvolve average rank (1.96) over three seeds and the highest mean gold and medal rates on MLE-bench Lite (43.94\% and 69.70\%) among evaluated methods.
On AlphaEvolve's fixed decision menus, it achieves a normalized policy value of 61.19\%, compared with 53.22\% for greedy parent selection.
These results support learning from experimental outcomes to guide subsequent allocation in agentic evolution.

\end{abstract}

\section{Introduction}
\label{sec:intro}

Language-model agents increasingly discover and improve algorithms through repeated code generation and execution.
Systems such as AlphaEvolve~\citep{novikov2025alphaevolve} and MLEvolve~\citep{du2026mlevolve} maintain candidate solutions, evaluate their performance, and use the results to guide subsequent modifications.
Each expansion generates and evaluates a modified child from an existing parent, consuming resources that could instead support another candidate.
Under a limited experimental budget, the agent must therefore decide which existing solution to expand next.
This allocation decision determines which opportunities receive further evaluation as evolution proceeds.

In practice, most existing systems allocate experiments through rule-based selection informed by observed performance and experimental history~\citep{jiang2025aide,novikov2025alphaevolve,liu2025mlmaster,du2026mlevolve}.
However, these rules do not explicitly learn to predict the gain from the next expansion and quantify uncertainty in that prediction.
A strong candidate may offer little further improvement, whereas a weaker candidate may produce a better child after refinement.
This motivates learning expansion gains from completed experiments and combining those predictions with parent performance to guide subsequent allocation.

Nevertheless, learning expansion outcomes is difficult because experimental feedback is sparse and the candidate set continually grows.
Newly generated solutions often have no expansion history, even when related candidates have already been evaluated.
Estimating each candidate independently would leave these observations disconnected from many subsequent decisions.
A shared predictive model can use similarities in measured performance, expansion history, and ancestry to inform related candidates.
Because these predictions rely on limited evidence, their uncertainty must also be represented when choosing the next expansion.
We therefore ask: \textit{How can an evolving agent learn from sparse experimental feedback to predict expansion outcomes and choose its next experiment?}

We introduce \textbf{\ours}, which allocates experiments by learning which candidates are likely to produce better solutions after further refinement.
The central idea is to let each completed experiment inform where to allocate the next experiment, including candidates with little direct evidence.
A Gaussian process combines experimental feedback and LLM assessments to learn expansion gains and uncertainty, sharing evidence across candidates.
Joint Thompson sampling~\citep{russo2018thompson} compares plausible expansion outcomes to choose the next parent, balancing promising refinements with opportunities whose value remains uncertain.
Each new result updates these predictions to guide subsequent experiments.
Our contributions are as follows:
\begin{itemize}
    \item We formulate parent selection through a joint posterior over expected expansion outcomes, linking predicted gains to measured parent performance.
    \item We develop a shared Gaussian-process surrogate that conditions on experimental feedback using parent performance, expansion history, ancestry, and language-model assessments.
    \item On 15 AlphaEvolve tasks, \ours{} achieves the best average rank (1.96).
    Across all 22 MLE-bench Lite tasks, it attains the highest mean gold and medal rates (43.94\% and 69.70\%) among evaluated methods.
    Both rates surpass those of the MLEvolve baseline~\citep{du2026mlevolve} under matched budgets.
\end{itemize}

\section{Related Work}
\label{sec:related}

\paragraph{Agentic Evolution and Solution Selection}

Agentic evolution improves candidate solutions through repeated generation and evaluation~\citep{zhang2026aevo}.
FunSearch~\citep{romeraparedes2024funsearch} and AlphaEvolve~\citep{novikov2025alphaevolve} can evaluate large numbers of functions or algorithms against programmatic scorers.
Machine-learning engineering agents~\citep{jiang2025aide,liu2025mlmaster,toledo2025aira,li2026praxist} evaluate computationally expensive training pipelines, limiting the number of candidates tested on benchmarks such as MLE-bench~\citep{chan2025mlebench}.

Most existing systems use rule-based selection informed by observed performance and search history.
Examples include selecting the best observed solution~\citep{jiang2025aide}, adding visitation bonuses~\citep{liu2025mlmaster}, and sampling according to performance~\citep{lange2025shinkaevolve,toledo2025aira}.
AlphaEvolve~\citep{novikov2025alphaevolve} maintains diversity through an evolutionary database inspired by MAP-Elites and island-based populations.
MLEvolve~\citep{du2026mlevolve} organizes solutions in a graph and uses progressive Monte Carlo graph search to shift experimental effort toward elite candidates over time.
These rules use feedback to guide exploration and exploitation, but do not explicitly learn a predictive distribution over the gain from the next expansion.

Language-model assessments can also identify promising candidates for further exploration.
I-MCTS~\citep{liang2025imcts} uses an LLM to evaluate solutions before costly rollouts, then progressively shifts its hybrid reward toward measured performance.
\ours{} combines both sources of evidence: observed performance and expansion history, together with LLM assessments of remaining improvement potential.
From these inputs, it learns a predictive distribution over expansion gains to guide selection under uncertainty.

\paragraph{Bayesian Optimization}
Gaussian-process Bayesian optimization~\citep{rasmussen2006gpml} models expensive evaluations and selects the next query using an acquisition function, such as expected improvement~\citep{jones1998ego} or an upper confidence bound~\citep{srinivas2010gpucb}.
Bayesian optimization has long allocated machine learning experiments over fixed configuration spaces~\citep{snoek2012practical} and extends to structured domains such as neural architectures~\citep{ru2021nasbowl}.

Recent efforts have explored combining large language models with Bayesian optimization.
LLAMBO~\citep{liu2024llambo} uses an LLM as surrogate and sampler, while BOPRO~\citep{agarwal2025bopro} uses Bayesian optimization to guide solution generation by an LLM.
We apply Bayesian optimization to parent selection over an evolving solution graph, learning expansion gains from completed experiments.
The model shares evidence across related candidates and guides allocation through joint Thompson sampling.

\section{Method}
\label{sec:method}
An AI agent iteratively generates, evaluates, and refines candidate solutions to improve performance under a limited experimental budget.
As these candidates accumulate into a solution graph, the agent must decide which node to expand next.
At decision time $t$, this graph is $G_t=(V_t,E_t)$, where $V_t$ contains evaluated solutions and $E_t$ records their derivation relations.
An evaluation function $s(\cdot)$ assigns each solution a score, with higher values indicating better performance.
For minimization tasks, $s$ is the negative of the evaluation metric.
Each parent in the eligible set $\mathcal P_t\subseteq V_t$ has a proposed operation for generating a child.
The agent selects one of these expansions for the next experiment.

\begin{figure}[!t]
    \centering
    \includegraphics[width=\linewidth]{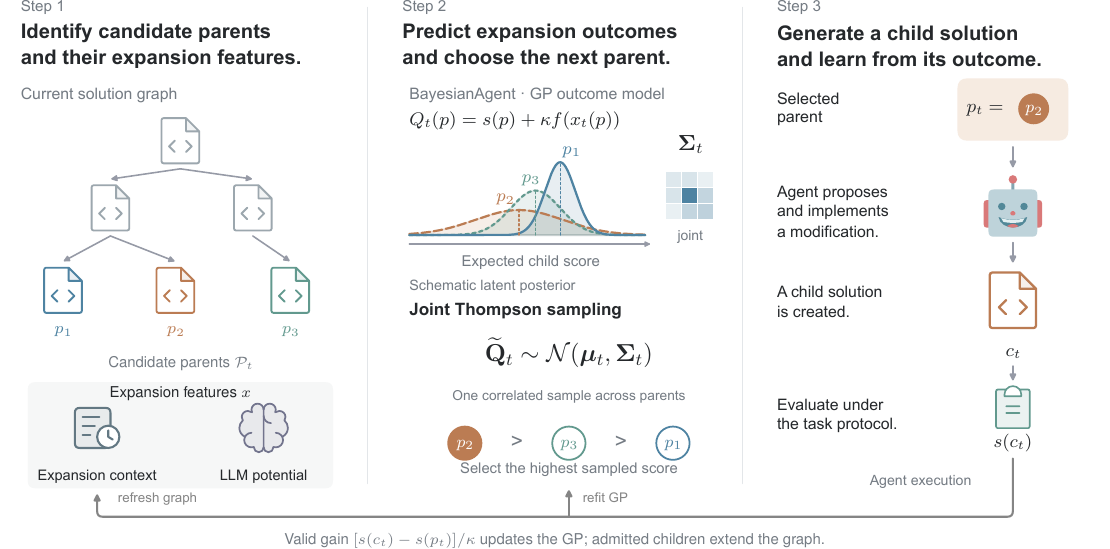}
    \caption{\textbf{Allocation and feedback in \ours.}
    At each step, the agent must decide which existing solution to refine next.
    A Gaussian process learns expansion gains from completed outcomes, using expansion context and LLM potential as inputs.
    Adding parent scores gives a joint posterior over expected child scores, which Thompson sampling uses to select an expansion.
    Evaluating the generated child provides feedback for the next decision.}
    \label{fig:method-overview}
\end{figure}

The parent's measured score describes its current quality, but leaves the gain from another expansion unknown.
\ours learns this gain from completed experiments, allowing an observed outcome to inform predictions for other, related expansions.
It combines these predictions with parent scores to form a joint posterior over expected child quality, then uses Thompson sampling to choose an expansion.
Figure~\ref{fig:method-overview} summarizes the allocation and feedback loop.

\subsection{Gaussian Process Modeling of Expansion Outcomes}
\label{sec:representation}
\label{sec:surrogate}

During agentic evolution, each experiment reveals the outcome of one chosen expansion, leaving most current candidates with little direct evidence of their improvement potential.
However, candidates with similar refinement histories or a shared initial solution may respond similarly to further changes.
We therefore use a Gaussian process (GP)~\citep{rasmussen2006gpml} to learn expansion gains jointly, sharing observations through a covariance model.
Its posterior describes both predicted gains and uncertainty about these predictions.

We model improvement over the parent so that each observation measures what the expansion added to an already evaluated solution.
For the $i$th valid expansion, let $p_i$ and $c_i$ denote its parent and child.
To keep gains on a consistent scale throughout evolution, we fix $\kappa>0$ using the initial solutions.
We define the observed normalized gain as
\begin{equation}
    y_i=\frac{s(c_i)-s(p_i)}{\kappa}.
    \label{eq:gain}
\end{equation}
Valid expansions produce children that satisfy the task's evaluation requirements and yield a finite score.
Negative gains are retained because they reveal refinements that reduced solution quality.

The input $x_i$ describes parent $p_i$ and its proposed expansion before child $c_i$ is generated.
It combines two sources available at selection: expansion context and LLM potential.
The expansion context includes the parent's performance, its gain over its own parent, and its root, the solution that starts its branch.
It also records the proposed operation and the gains and attempt counts from previous expansions of that parent using the same operation.
LLM potential complements this history with an LLM-generated assessment of remaining improvement potential, based on the parent's solution and evaluation evidence.
The assessor rates remaining improvement potential as low, moderate, or high, encoded as $r\in\{-1,0,1\}$; a missing assessment is assigned the neutral value zero.
Appendix~\ref{app:representation} details the features and rating criteria.

Given these inputs, we model the expected normalized gain conditional on a valid expansion as a latent function $f(x)$.
The observed gain $y_i$ may differ from $f(x_i)$; we represent this deviation by an observation error $\epsilon_i$:
\begin{equation}
    y_i=f(x_i)+\epsilon_i,\qquad
    f\sim\mathcal{GP}(\mu_0,k),\qquad
    \epsilon_i\overset{\mathrm{iid}}{\sim}\mathcal N(0,\sigma_n^2).
    \label{eq:gp}
\end{equation}
Here $\mu_0(x)$ is the prior mean, whose construction from LLM potential is explained below.
The kernel $k(x,x')$ is the prior covariance between expected gains at inputs $x$ and $x'$.
The observation errors $\epsilon_i$ have variance $\sigma_n^2$ and are mutually independent and independent of $f$; the latent gains remain correlated through $k$.

The LLM rating indicates improvement potential, but not the size of the expected gain.
We model its contribution as $\theta r$, where the coefficient $\theta$ is shared across candidates and learned from observed gains.
To represent our initial uncertainty, we assign $\theta\sim\mathcal N(\mu_\theta,\sigma_\theta^2)$, with prior mean $\mu_\theta$ and variance $\sigma_\theta^2$.
We write $f(x)=\theta r+g(x)$, where $g(x)$ captures variation in expected gains beyond the LLM rating.
The residual $g$ has a zero-mean GP prior with covariance $k_{\mathrm{context}}+k_{\mathrm{root}}$, independent of $\theta$.
These components describe similar expansion contexts and descendants of a shared root, respectively.\footnote{Following MLEvolve~\citep{du2026mlevolve}, we initialize three drafts as roots, potentially representing different model families (e.g., MLPs or CNNs). Appendix~\ref{app:root-examples} provides examples of solutions sharing a root.}
Integrating out $\theta$ gives the mean and covariance
\begin{align}
    \mu_0(x)&=\mu_\theta r,\label{eq:mean}\\
    k(x,x')&=k_{\mathrm{context}}(x,x')+k_{\mathrm{root}}(x,x')+\sigma_\theta^2rr'.\label{eq:kernel}
\end{align}
Here $r$ and $r'$ are the potential ratings in $x$ and $x'$, respectively.
Observed gains update the shared coefficient, changing how strongly LLM ratings influence predictions across candidates.

The \textit{context kernel} $k_{\mathrm{context}}$ shares evidence across roots with similar expansion contexts and proposed operations.
It uses a four-dimensional vector $z$ encoding parent performance, gain over its own parent, historical mean expansion gain, and attempt count.
The last two summarize gain and attempt histories for the same parent--operation pair.
We use Mat\'ern-$3/2$ similarity~\citep{rasmussen2006gpml} to assign greater covariance between expansion gains when these feature vectors are closer.
Because similar parents can respond differently to different operations, a categorical factor gives greater weight to matching proposed operations $o$.
For example, independently developed solutions with similar scores and little refinement history may offer comparable improvement opportunities under the same operation.
The \textit{root kernel} $k_{\mathrm{root}}$ captures inherited model structures or training procedures among descendants of a shared root solution.
As descendants are refined, their performance can diverge; we therefore use score similarity to modulate this shared-root covariance.
It adds Mat\'ern-$3/2$ covariance in standardized parent performance $v=(s(p)-s_{\mathrm{ref}})/\kappa$ only when inputs share the same root identifier $b$.
Here $s_{\mathrm{ref}}$ is the initial-score median, and the additional covariance weakens as the descendants' performance diverges.
For example, descendants retaining the same training procedure may share limitations, making one refinement's outcome informative about opportunities within that root.
Appendix~\ref{app:kernel} specifies both kernels and their parameters.

\subsection{Posterior Inference}
\label{sec:posterior-inference}

Posterior inference uses observed expansion gains to revise our expectations of how much current candidates can improve.
We collect the recorded feature--gain pairs $(x_i,y_i)$ from completed valid expansions in $\mathcal D_t$.
There are $n=|\mathcal D_t|$ such observations and $m=|\mathcal P_t|$ current candidate parents.\footnote{Both counts depend on decision time $t$; we write $m$ and $n$ for $m_t$ and $n_t$ to simplify notation.}
The current input $x_t(p)$ uses the same representation as historical $x_i$, evaluated for parent $p$ and its proposed expansion at time $t$.
Given $\mathcal D_t$, the posterior over the candidates' expected normalized gains $f(x_t(p))$ is jointly Gaussian.
Its mean vector $\boldsymbol\mu_t^{f}\in\mathbb R^{m}$ and covariance matrix $\mathbf C_t\in\mathbb R^{m\times m}$ summarize the predicted gains and their uncertainty.
For any two candidate parents $p,p'\in\mathcal P_t$, their entries are
\begin{equation}
    \begin{aligned}
        (\boldsymbol\mu_t^{f})_p&=\mathbb E[f(x_t(p))\mid\mathcal D_t],\\
        (\mathbf C_t)_{p,p'}&=\operatorname{Cov}\!\left[f(x_t(p)),f(x_t(p'))\mid\mathcal D_t\right].
    \end{aligned}
    \label{eq:gain-moments}
\end{equation}
Diagonal entries of $\mathbf C_t$ describe each candidate's uncertainty; off-diagonal entries describe how their expected gains vary together.
To make this update explicit, let $X$ collect the $n$ observed inputs, $\mathbf y\in\mathbb R^n$ their gains, and $X_t$ the $m$ candidate inputs.
For input arrays $U,V$, define $[K(U,V)]_{ij}=k(u_i,v_j)$, where $u_i,v_j$ are their respective rows.
Write $\mu_0(U)$ for the vector of prior means at $U$.
The matrix $A=K(X,X)+\sigma_n^2 I_n\in\mathbb R^{n\times n}$ is the covariance of historical observations, including noise; $I_n$ is the identity matrix.
The cross-covariance $K(X_t,X)\in\mathbb R^{m\times n}$ links current candidates to historical experiments, and $K(X,X_t)$ is its transpose.
The matrix $K(X_t,X_t)\in\mathbb R^{m\times m}$ describes prior covariance among current candidates.
Conditioning under the noise model in Equation~\ref{eq:gp} gives
\begin{equation}
    \begin{aligned}
        \boldsymbol\mu_t^f&=\mu_0(X_t)+K(X_t,X)A^{-1}[\mathbf y-\mu_0(X)],\\
        \mathbf C_t&=K(X_t,X_t)-K(X_t,X)A^{-1}K(X,X_t).
    \end{aligned}
    \label{eq:kernel-to-posterior}
\end{equation}
The posterior mean adjusts prior predictions according to how much observed gains exceed or fall short of expectations, with covariance determining how this feedback affects each candidate.
The covariance update accounts for uncertainty resolved by those observations, conditional on the fitted kernel parameters (Appendix~\ref{app:inference}).

The posterior above predicts gains relative to each parent.
A larger gain may still yield a worse child if the parent starts from a lower score.
We therefore restore score units with $\kappa$ and add the parent score $s(p)$ to define the latent expected child score $Q_t(p)$.
Let $\mathbf Q_t$ and $\mathbf s_t$ collect expected child scores and measured parent scores in the same candidate order as $\boldsymbol\mu_t^f$ and $\mathbf C_t$:
\begin{equation}
    \begin{aligned}
        Q_t(p)&=s(p)+\kappa f(x_t(p)),\qquad
        &\mathbf Q_t\mid\mathcal D_t&\sim\mathcal N(\boldsymbol\mu_t,\boldsymbol\Sigma_t),\\
        \boldsymbol\mu_t&=\mathbf s_t+\kappa\boldsymbol\mu_t^{f},\qquad
        &\boldsymbol\Sigma_t&=\kappa^2\mathbf C_t.
    \end{aligned}
    \label{eq:child-posterior}
\end{equation}
Here $\boldsymbol\mu_t\in\mathbb R^{m}$ and $\boldsymbol\Sigma_t\in\mathbb R^{m\times m}$ are the posterior mean and covariance of expected child scores.
Parent scores shift only the mean; rescaling gains multiplies covariance by $\kappa^2$.
We use this joint posterior to select the next parent through Thompson sampling.

\subsection{Posterior-Guided Expansion Selection}
\label{sec:thompson}

Selecting only the highest posterior mean can overlook uncertain candidates that may yield better solutions.
We therefore use Thompson sampling~\citep{russo2018thompson} to explore plausible alternatives while favoring candidates with higher predicted quality.
We sample child scores jointly to preserve correlations from shared evidence, then select the parent with the highest sampled score:
\begin{equation}
    \widetilde{\mathbf Q}_t\sim\mathcal N(\boldsymbol\mu_t,\boldsymbol\Sigma_t),\qquad
    p_t\in\arg\max_{p\in\mathcal P_t}\widetilde Q_t(p).
    \label{eq:ts}
\end{equation}
To generate correlated draws, we use $\widetilde{\mathbf Q}_t=\boldsymbol\mu_t+L_t\boldsymbol\xi$, where $\boldsymbol\xi\sim\mathcal N(0,I_m)$ and $L_tL_t^\top=\boldsymbol\Sigma_t$.
The factor $L_t\in\mathbb R^{m\times m}$ converts independent sampling variables $\boldsymbol\xi\in\mathbb R^m$ into correlated deviations from the posterior mean.
Observation errors $\epsilon_i$ instead describe deviations of realized gains from their expectations.
Execution noise informs inference but is not added to these draws, which compare expected quality rather than individual noisy outcomes.

Joint sampling compares candidates under a common, plausible realization of their expected child scores.
For positively correlated candidates, an optimistic draw tends to raise both scores, while a pessimistic draw tends to lower both.
Because the scores tend to move together, uncertainty about their absolute quality can coexist with greater confidence in their relative ranking.
Holding the candidates' means and individual uncertainties fixed, stronger positive correlation therefore makes reversals of their mean ranking less likely.

After selecting $p_t$, the generation agent produces and evaluates a child solution $c_t$.
A valid outcome extends the graph and updates the GP with the recorded input and observed gain, informing subsequent decisions.
Appendix~\ref{app:feedback} specifies the treatment of failed and unfinished attempts.

\section{Experiments}
\label{sec:experiments}

We compare \ours{} with three allocation baselines in the MLEvolve~\citep{du2026mlevolve} framework on AlphaEvolve and MLE-bench Lite under benchmark-specific budgets.
We then examine the roles of root covariance, LLM potential assessments, and posterior sampling.
Appendix~\ref{app:autolab} reports supplementary AutoLab~\citep{xu2026autolab} experiments, including the settings and results.

\begin{table}[!t]
\centering
\caption{\textbf{Three-seed results on the 15 AlphaEvolve tasks.} Entries give the mean verifier score over 3 seeds, with the sample standard deviation in parentheses. Arrows indicate the preferred direction. Bold marks the best task mean using unrounded values, with ties within $10^{-10}$. Average ranks are computed among the four methods within each task and seed, then averaged over all 45 task--seed pairs.}
\label{tab:alphaevolve-main}
\footnotesize
\renewcommand{\arraystretch}{1.1}
\setlength{\tabcolsep}{3pt}
\newcommand{\aescore}[2]{#1 (#2)}
\sbox0{\begin{tabular}{lc >{\columncolor{aeOurs}}r rrr}
\toprule
\textbf{Task} & $\uparrow\!/\!\downarrow$ & \cellcolor{aeOursHead}\textbf{\ours{}} & \textbf{MLEvolve} & \textbf{Greedy} & \textbf{Agent-rating} \\
\midrule
Hexagon packing & $\downarrow$ & \aescore{3.931683}{0.004612} & \aescore{3.932868}{0.005161} & \aescore{\textbf{3.930539}}{0.005354} & \aescore{3.990223}{0.042025} \\
Circle packing (square) & $\uparrow$ & \aescore{\textbf{2.635983}}{\ensuremath{1.5\!\times\!10^{-8}}} & \aescore{2.633451}{0.004386} & \aescore{2.633037}{0.002666} & \aescore{2.629018}{0.005411} \\
Circle packing (rectangle) & $\uparrow$ & \aescore{\textbf{2.365832}}{\ensuremath{6.4\!\times\!10^{-10}}} & \aescore{2.365832}{\ensuremath{3.5\!\times\!10^{-10}}} & \aescore{2.365018}{0.000792} & \aescore{2.360942}{0.004799} \\
Heilbronn (convex) & $\uparrow$ & \aescore{\textbf{0.029563}}{0.000702} & \aescore{0.029328}{0.001541} & \aescore{0.027710}{0.000762} & \aescore{0.028429}{0.000270} \\
Heilbronn (triangle) & $\uparrow$ & \aescore{0.036251}{0.000483} & \aescore{0.035483}{0.001814} & \aescore{\textbf{0.036409}}{0.000209} & \aescore{0.036350}{0.000308} \\
Kissing number ($d=11$) & $\uparrow$ & \aescore{\textbf{378.7}}{81.3} & \aescore{292.3}{117.2} & \aescore{272.3}{79.0} & \aescore{259.0}{93.1} \\
Sums and differences 1 & $\uparrow$ & \aescore{1.110302}{0.000983} & \aescore{1.109543}{0.000000} & \aescore{\textbf{1.115910}}{0.012110} & \aescore{1.111663}{0.002271} \\
Sums and differences 2 & $\uparrow$ & \aescore{1.109543}{0.000000} & \aescore{1.108934}{0.001421} & \aescore{1.108799}{0.001289} & \aescore{\textbf{1.109988}}{0.000770} \\
Uncertainty inequality & $\downarrow$ & \aescore{\textbf{0.352099}}{\ensuremath{9.3\!\times\!10^{-15}}} & \aescore{\textbf{0.352099}}{\ensuremath{2.2\!\times\!10^{-13}}} & \aescore{0.352099}{\ensuremath{3.7\!\times\!10^{-10}}} & \aescore{\textbf{0.352099}}{\ensuremath{4.5\!\times\!10^{-15}}} \\
First autocorrelation & $\downarrow$ & \aescore{1.520322}{0.003144} & \aescore{\textbf{1.515808}}{0.000629} & \aescore{1.533851}{0.016829} & \aescore{1.593078}{0.086310} \\
Third autocorrelation (var.) & $\downarrow$ & \aescore{\textbf{1.461999}}{0.001455} & \aescore{1.467990}{0.003435} & \aescore{1.470000}{0.011591} & \aescore{1.477322}{0.020559} \\
Third autocorrelation & $\downarrow$ & \aescore{1.471759}{0.015281} & \aescore{1.465261}{0.002465} & \aescore{\textbf{1.461912}}{0.007021} & \aescore{1.514180}{0.063468} \\
Second autocorrelation & $\uparrow$ & \aescore{\textbf{0.883328}}{0.017220} & \aescore{0.870154}{0.012986} & \aescore{0.875051}{0.001307} & \aescore{0.861083}{0.007940} \\
Max-to-min distance ratio & $\downarrow$ & \aescore{\textbf{12.889230}}{\ensuremath{2.2\!\times\!10^{-15}}} & \aescore{\textbf{12.889230}}{\ensuremath{4.7\!\times\!10^{-15}}} & \aescore{\textbf{12.889230}}{\ensuremath{6.4\!\times\!10^{-15}}} & \aescore{\textbf{12.889230}}{\ensuremath{1.3\!\times\!10^{-15}}} \\
Minimum overlap & $\downarrow$ & \aescore{0.381707}{0.000671} & \aescore{\textbf{0.381582}}{0.000669} & \aescore{0.382198}{0.000963} & \aescore{0.382883}{0.001996} \\
\midrule
\rowcolor{aeSummary}
\textbf{Average rank} & $\downarrow$ & \textbf{1.96} & 2.33 & 2.66 & 3.06 \\
\bottomrule
\end{tabular}}
\ifdim\wd0>\linewidth\resizebox{\linewidth}{!}{\usebox0}\else\usebox0\fi
\end{table}

\subsection{Setup}
\label{sec:setup}

\paragraph{Benchmarks.}
For mathematical optimization, we use the same 15 AlphaEvolve~\citep{novikov2025alphaevolve} tasks evaluated by MLEvolve~\citep{du2026mlevolve}.
They span geometric packing, additive combinatorics, autocorrelation inequalities, and distance-ratio and overlap problems.
Each task provides an executable verifier and a task-specific objective.
For machine-learning engineering, we evaluate all 22 competitions in MLE-bench Lite, the low-complexity split of MLE-bench~\citep{chan2025mlebench}, covering image, text, audio, and tabular prediction.
Tables~\ref{tab:alphaevolve-main} and~\ref{tab:mlebench-main} report the complete task-level results for the two benchmarks, respectively.

\paragraph{Methods.}
\textbf{Ours} denotes \ours.
\textbf{MLEvolve}~\citep{du2026mlevolve} uses its original progressive Monte Carlo graph search (MCGS) policy, which combines UCT traversal with an increasing emphasis on elite solutions.
\textbf{Parent-metric-greedy} (\emph{Greedy}) selects an eligible parent with the best observed task utility.
\textbf{Agent-rating-only} (\emph{Agent-rating}) selects the parent with the highest recorded LLM assessment of remaining improvement potential.

\begin{table}[!t]
    \centering
    \caption{\textbf{Three-seed MLE-bench Lite results on all 22 tasks.}
    Entries show mean official held-out scores over 3 seeds, with sample standard deviations in parentheses.
    Arrows indicate the preferred direction. Bold marks the best mean, including ties, using scores before display rounding.
    The last two rows report mean rates and their sample standard deviations over the three seeds.}
    \label{tab:mlebench-main}
    \footnotesize
    \renewcommand{\arraystretch}{1.1}
    \setlength{\tabcolsep}{3pt}
    \newcommand{\mlescore}[2]{#1 (#2)}
    \sbox0{\begin{tabular}{lc >{\columncolor{mleOurs}}r rrr}
        \toprule
        \textbf{Task} & $\uparrow\!/\!\downarrow$ &
        \cellcolor{mleOursHead}\textbf{\ours{}} & \textbf{MLEvolve} & \textbf{Greedy} & \textbf{Agent-rating} \\
        \midrule
        Aerial Cactus Identification & $\uparrow$ & \mlescore{\textbf{1.000000}}{0.000000} & \mlescore{0.999997}{0.000006} & \mlescore{0.999993}{0.000012} & \mlescore{0.999997}{0.000006} \\
        APTOS 2019 Blindness & $\uparrow$ & \mlescore{0.924757}{0.010567} & \mlescore{0.914850}{0.021477} & \mlescore{0.913807}{0.030385} & \mlescore{\textbf{0.927423}}{0.011328} \\
        Denoising Dirty Documents & $\downarrow$ & \mlescore{0.008723}{0.001205} & \mlescore{\textbf{0.008073}}{0.000362} & \mlescore{0.008200}{0.000368} & \mlescore{0.008733}{0.000871} \\
        Insult Detection & $\uparrow$ & \mlescore{0.958003}{0.002162} & \mlescore{0.958540}{0.000959} & \mlescore{0.956487}{0.003810} & \mlescore{\textbf{0.960450}}{0.000795} \\
        Dog Breed Identification & $\downarrow$ & \mlescore{0.346563}{0.028238} & \mlescore{0.344820}{0.003851} & \mlescore{\textbf{0.342540}}{0.013764} & \mlescore{0.347490}{0.019966} \\
        Dogs vs. Cats & $\downarrow$ & \mlescore{0.002747}{0.001696} & \mlescore{0.002440}{0.000386} & \mlescore{0.002620}{0.001589} & \mlescore{\textbf{0.002253}}{0.000244} \\
        Histopathologic Cancer & $\uparrow$ & \mlescore{0.994057}{0.003248} & \mlescore{\textbf{0.995600}}{0.002789} & \mlescore{0.994360}{0.003613} & \mlescore{0.994330}{0.001153} \\
        Jigsaw Toxic Comments & $\uparrow$ & \mlescore{\textbf{0.986223}}{0.000702} & \mlescore{0.983557}{0.003592} & \mlescore{0.985390}{0.001965} & \mlescore{0.983353}{0.001501} \\
        Leaf Classification & $\downarrow$ & \mlescore{0.125390}{0.206742} & \mlescore{0.008407}{0.008306} & \mlescore{0.020517}{0.021952} & \mlescore{\textbf{0.002827}}{0.002400} \\
        MLSP 2013 Birds & $\uparrow$ & \mlescore{\textbf{0.919613}}{0.028090} & \mlescore{0.885477}{0.040198} & \mlescore{0.900257}{0.050936} & \mlescore{0.893333}{0.015498} \\
        NYC Taxi Fare Prediction & $\downarrow$ & \mlescore{4.618690}{0.625032} & \mlescore{4.830243}{1.218805} & \mlescore{\textbf{4.251080}}{0.354343} & \mlescore{4.736587}{0.911316} \\
        NOMAD 2018 Conductors & $\downarrow$ & \mlescore{0.052247}{0.002979} & \mlescore{0.050667}{0.001981} & \mlescore{\textbf{0.050037}}{0.001582} & \mlescore{0.053133}{0.001770} \\
        Plant Pathology 2020 & $\uparrow$ & \mlescore{\textbf{0.996767}}{0.002160} & \mlescore{0.994350}{0.008244} & \mlescore{0.993447}{0.000575} & \mlescore{0.996283}{0.002690} \\
        Random Acts of Pizza & $\uparrow$ & \mlescore{0.695160}{0.005689} & \mlescore{0.669613}{0.037149} & \mlescore{\textbf{0.695767}}{0.001795} & \mlescore{0.693887}{0.015124} \\
        RANZCR CLiP Catheter/Line & $\uparrow$ & \mlescore{\textbf{0.932980}}{0.032920} & \mlescore{0.900883}{0.009905} & \mlescore{0.926570}{0.044475} & \mlescore{0.927340}{0.023656} \\
        SIIM--ISIC Melanoma & $\uparrow$ & \mlescore{0.892003}{0.023897} & \mlescore{\textbf{0.919247}}{0.002867} & \mlescore{0.905703}{0.017712} & \mlescore{0.919163}{0.017739} \\
        Spooky Author Identification & $\downarrow$ & \mlescore{0.261190}{0.021165} & \mlescore{\textbf{0.210100}}{0.012968} & \mlescore{0.231153}{0.008289} & \mlescore{0.226583}{0.005511} \\
        Tabular Playground (Dec. 2021) & $\uparrow$ & \mlescore{0.962943}{0.000179} & \mlescore{0.962740}{0.000256} & \mlescore{\textbf{0.963063}}{0.000166} & \mlescore{0.962927}{0.000210} \\
        Tabular Playground (May 2022) & $\uparrow$ & \mlescore{0.997070}{0.000046} & \mlescore{0.994853}{0.004121} & \mlescore{0.994907}{0.003834} & \mlescore{\textbf{0.997193}}{0.000193} \\
        English Text Normalization & $\uparrow$ & \mlescore{0.992827}{0.001259} & \mlescore{\textbf{0.993227}}{0.005561} & \mlescore{0.956943}{0.059005} & \mlescore{0.991543}{0.000380} \\
        Russian Text Normalization & $\uparrow$ & \mlescore{\textbf{0.979417}}{0.000647} & \mlescore{0.977540}{0.003521} & \mlescore{0.978773}{0.003771} & \mlescore{0.966807}{0.018057} \\
        ICML 2013 Whale Challenge & $\uparrow$ & \mlescore{\textbf{0.992140}}{0.001031} & \mlescore{0.990650}{0.003390} & \mlescore{0.988067}{0.006196} & \mlescore{0.990620}{0.005466} \\
        \midrule
        \rowcolor{mleSummary}
        \textbf{Gold rate (\%)} & $\uparrow$ & \mlescore{\textbf{43.94}}{6.94} & \mlescore{39.39}{2.62} & \mlescore{40.91}{4.55} & \mlescore{40.91}{0.00} \\
        \rowcolor{mleSummary}
        \textbf{Medal rate (\%)} & $\uparrow$ & \mlescore{\textbf{69.70}}{2.62} & \mlescore{57.58}{2.62} & \mlescore{62.12}{5.25} & \mlescore{66.67}{2.62} \\
        \bottomrule
    \end{tabular}}
    \ifdim\wd0>\linewidth\resizebox{\linewidth}{!}{\usebox0}\else\usebox0\fi
\end{table}

\paragraph{Budgets and implementation.}

AlphaEvolve runs use three seeds (42, 43, and 44), each with a 4-hour active-time budget, at most 500 evolution steps, and a 1{,}000-second execution cap per candidate. Each run uses 21 CPUs across three search slots.
MLE-bench Lite runs use seeds 42, 43, and 44, with a 12-hour allocation and one NVIDIA A100 per run.
Both benchmarks use GPT-6-luna through Codex with medium reasoning effort.

\paragraph{Metrics and reporting.}

For AlphaEvolve, we report mean and sample standard deviation of final verifier scores over three seeds in their original objective units. We rank methods within each task and seed, then average over all 45 task--seed pairs.
Lower average rank is better; scores within an absolute tolerance of $10^{-10}$ are treated as ties and receive mean ranks.
For MLE-bench Lite~\citep{chan2025mlebench}, we report the fraction of tasks earning gold (\emph{gold rate}), followed by the fraction earning at least bronze (\emph{medal rate}).
Medals are determined using official held-out submission scores and the benchmark's leaderboard thresholds.

Both rates use all 22 tasks within each seed. We report the mean and sample standard deviation of each task score and each rate across the three seeds.
Internal validation scores guide evolution but do not determine the reported medals.
Appendices~\ref{app:kernel} and~\ref{app:inference} specify the covariance construction and posterior inference.

\subsection{Main Results}
\label{sec:results}

\paragraph{AlphaEvolve.}
Table~\ref{tab:alphaevolve-main} reports results on the 15 mathematical optimization tasks.

\ours{} achieves the best average rank of \textbf{1.96}, compared with 2.33 for MLEvolve, 2.66 for Greedy, and 3.06 for Agent-rating.
It wins 22 of 45 paired task--seed comparisons against MLEvolve, with 11 ties and 12 losses.
On the 11-dimensional kissing-number task, it reaches a mean verifier score of 378.7 (sample standard deviation 81.3).
The advantage over Greedy and Agent-rating supports allocating experiments using learned expansion gains alongside parent quality.
Appendices~\ref{app:alphaevolve-three-seed} and~\ref{app:alphaevolve-single-seed} provide paired comparisons and the single-seed results, respectively.

\paragraph{MLE-bench Lite.}
Table~\ref{tab:mlebench-main} reports held-out scores and medal attainment on all 22 competitions.

\ours{} achieves the highest \textbf{mean gold rate of 43.94\%} (29/66) and \textbf{mean medal rate of 69.70\%} (46/66) across three seeds, compared with 39.39\% and 57.58\% for MLEvolve.
Appendix~\ref{app:mlebench-single-seed} reports the single-seed results.

\subsection{Offline Decision Evaluation}
\label{sec:offline-decisions}

Following the replay design of \mbox{Dream-RSI~\citep{zheng2026dreamrsi}}, we evaluate allocation decisions in a replay simulator built from a shared, fixed set of recorded expansion histories on AlphaEvolve. The replay simulator reveals a recorded expansion outcome only after the corresponding action is chosen. Each expansion attempt counts toward the proposal budget. Fixed decision menus compare choices under the same recorded expansion history using repeated outcomes for alternative actions. We report normalized area under the incumbent-improvement curve (AUC) in the replay simulator and normalized policy value (NPV) for fixed menus, with NPV averaged over tasks with positive reference values.

\begin{figure}[!t]
    \centering
    \includegraphics[width=0.72\linewidth]{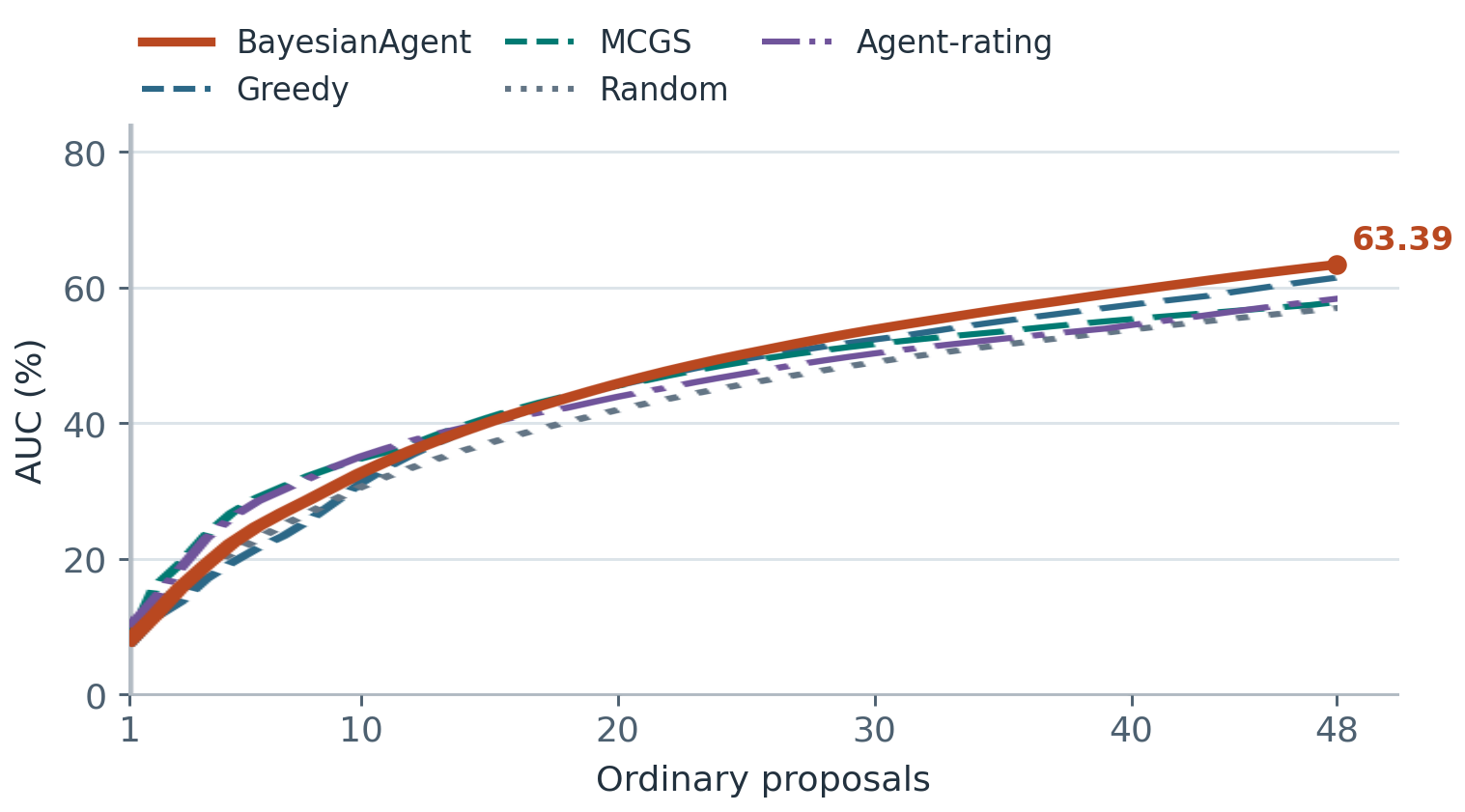}
    \caption{\textbf{Allocation performance in the replay simulator.} AUC summarizes normalized incumbent improvement as the ordinary-proposal budget increases.}
    \label{fig:alphaevolve-offline-auc}
\end{figure}

\begin{figure}[!t]
    \centering
    \includegraphics[width=0.72\linewidth]{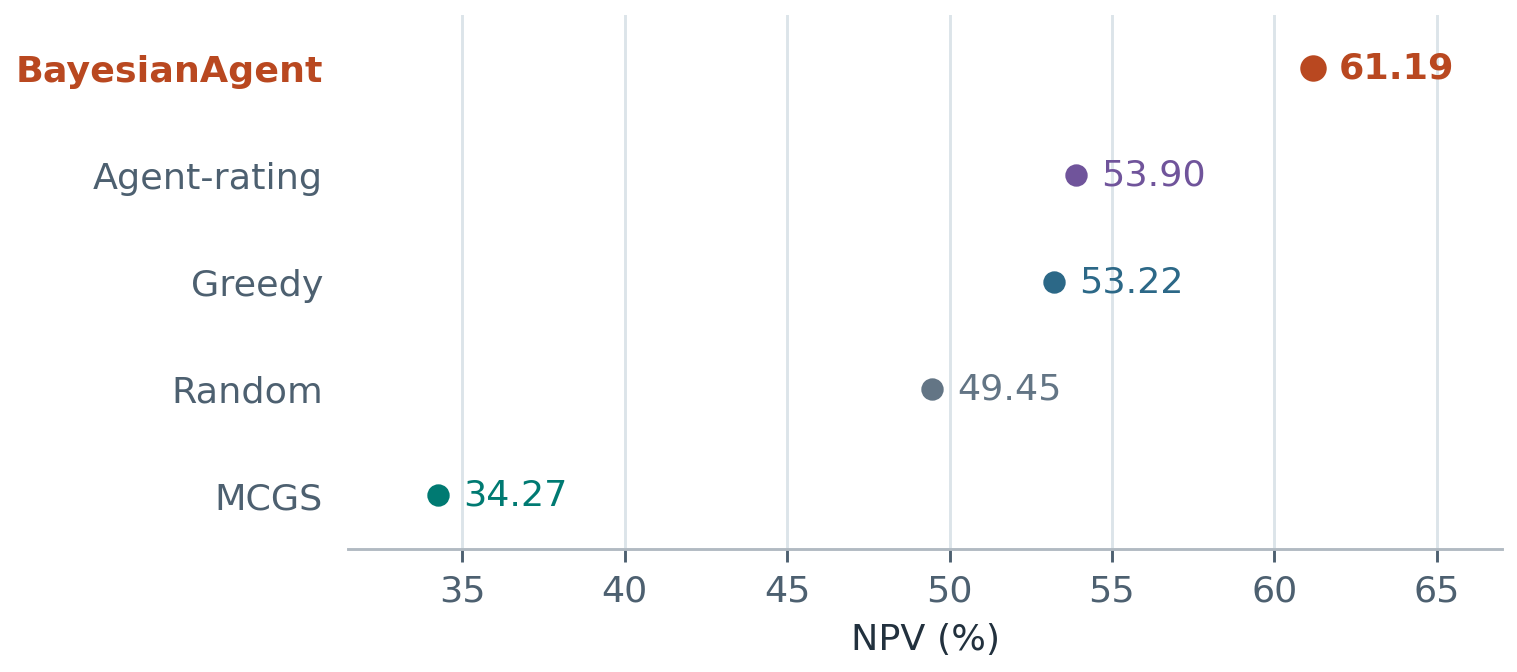}
    \caption{\textbf{Fixed-menu allocation performance.} NPV evaluates choices from a common decision history using repeated action outcomes. Values are equal-task means over the twelve tasks with positive references.}
    \label{fig:alphaevolve-offline-npv}
\end{figure}

Figure~\ref{fig:alphaevolve-offline-auc} shows performance in the replay simulator, and Figure~\ref{fig:alphaevolve-offline-npv} compares fixed-menu decisions. Among these five policies, \ours{} has the highest mean AUC and NPV (63.39\% and 61.19\%), compared with 61.47\% and 53.22\% for Greedy. We report AUC at the largest proposal budget reached by every replay run. The fixed-menu NPV advantage links the gain predictions to choices with higher normalized expected improvement under the same recorded history and candidate set. Appendix~\ref{app:alphaevolve-offline} describes the recorded expansion histories, replay simulator, metric definitions, and acquisition and GP controls.

\subsection{Ablations}
\label{sec:ablations}

We compare eight ablations of the BO method on the 15 AlphaEvolve tasks with three seeds each.
The \textbf{w/o root covariance} variant removes $k_{\mathrm{root}}$ from Equation~\ref{eq:kernel} while retaining context and potential-assessment terms.
\textbf{Context-only} additionally removes the assessment-dependent mean and covariance, leaving a zero-mean GP with the context kernel alone.
Both variants retain joint Thompson sampling.

\textbf{Posterior mean} retains the full GP, root covariance, LLM potential assessments, and online updates.
It replaces joint Thompson sampling with deterministic selection of the parent having the largest posterior mean of expected child score, $p_t\in\arg\max_{p\in\mathcal P_t}(\boldsymbol\mu_t)_p$.

\textbf{Independent-TS} retains the same GP and samples independently from each candidate's marginal posterior.
\textbf{GP-UCB} selects by adding one latent posterior standard deviation to each candidate's posterior mean child score.
Appendix~\ref{app:alphaevolve-three-seed} specifies the additional controls for covariance and LLM potential.

\begin{figure}[!t]
    \centering
    \includegraphics[width=0.9\linewidth]{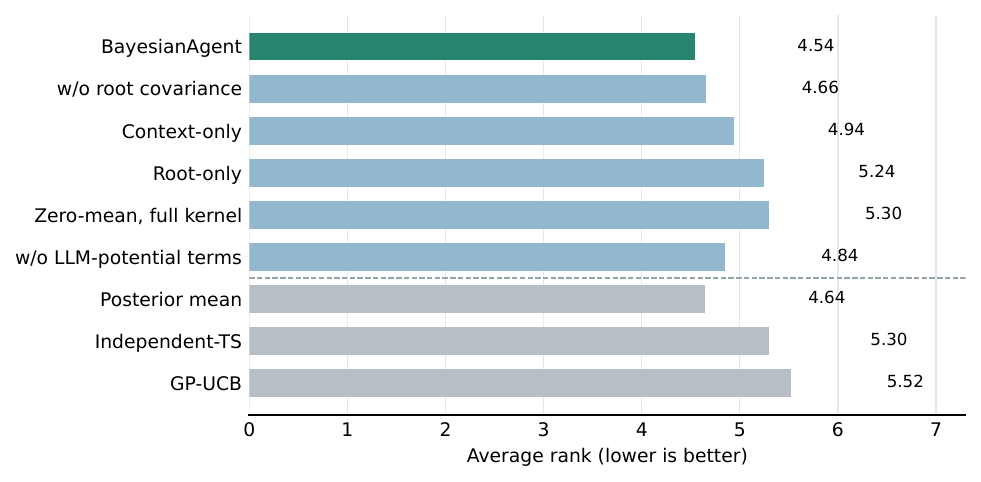}
    \caption{\textbf{Three-seed AlphaEvolve ablations.}
    Bars show average ranks over 15 tasks and three seeds, with all nine methods ranked jointly within each task and seed (lower is better).
    The dashed line separates model-component controls from acquisition controls.}
    \label{fig:alphaevolve-ablation-three-seed}
\end{figure}

Figure~\ref{fig:alphaevolve-ablation-three-seed} ranks the full method and its eight ablations jointly within each task and seed.
The full method achieves the lowest average rank of \textbf{4.54}.
The higher ranks after removing root covariance or LLM-potential terms support sharing feedback among descendants of a common root and incorporating potential assessments into allocation.
The lower rank than posterior-mean selection and Independent-TS also supports accounting for posterior uncertainty and correlations between candidates.

\section{Conclusion}
\label{sec:conclusion}

We introduced \ours{} to learn where to invest experiments in agentic evolution.
Its Gaussian process shares evidence across candidates, and joint Thompson sampling combines predicted gains, uncertainty, and parent performance to select expansions.
Under matched budgets, it achieves the best AlphaEvolve average rank and the highest mean gold and medal rates on MLE-bench Lite among evaluated methods.
In AlphaEvolve's offline replay and fixed decision menus, it outperforms greedy parent selection on incumbent-improvement AUC and normalized policy value.
Future work should assess uncertainty calibration and model failures and longer-term outcomes.

\subsection*{AI use statement}
We used GPT and Claude to assist with manuscript preparation, including drafting, translation, language editing, and organizing and interpreting experimental results. The language models used for candidate generation, feedback, and potential assessment are part of the experimental method and are described in Section~\ref{sec:setup} and Appendix~\ref{app:details}. The authors are responsible for reviewing the AI-assisted material and for the accuracy of the final text, scientific claims, experimental results, and references.

\subsection*{Ethics statement}
All experiments are conducted on publicly available databases. We follow established ethical guidelines in data usage and acknowledge that historical biases present in these resources may be reflected in our results, which is independent of model development.

\subsection*{Reproducibility statement}
To facilitate reproducibility, Section~\ref{sec:method} describes the Gaussian-process
surrogate, posterior inference, and joint Thompson sampling used by
BayesianAgent. Appendix~\ref{app:model-details} specifies the expansion features, score
normalization, potential-assessment criteria, covariance functions,
hyperparameter-fitting procedure, numerical
implementation, and handling of failed and unfinished attempts.
Appendix~\ref{app:details} describes candidate construction and integration with the
MLEvolve execution framework. Section~\ref{sec:setup} and Appendix~\ref{app:experimental-protocol} provide the
benchmark tasks, baseline policies, experimental budgets, computational
resources, and evaluation protocols, including the rules
used to determine MLE-bench Lite medals. Appendix~\ref{app:experimental-protocol} also
documents execution-condition differences relevant to interpreting
the comparisons. Appendix~\ref{app:alphaevolve-offline} specifies the recorded expansion histories,
replay simulator, fixed decision menus, and evaluation metrics. Appendix~\ref{sec:kissing-case-study}
specifies the convergence-reporting procedure.
We will release our implementation upon publication to support
independent reproduction of the reported results.

\bibliographystyle{plainnat}
\bibliography{references}

\appendix
\clearpage
\section*{Appendix Contents}
\startcontents[appendix]
\printcontents[appendix]{}{1}{\setcounter{tocdepth}{2}}
\clearpage
\section{\ours Representation and Inference Details}
\label{app:model-details}

\subsection{Expansion Representation}
\label{app:representation}

\paragraph{Expansion context.}
To predict an expansion before its child exists, we describe the parent and the operation proposed for it.
Before each decision, the execution system supplies one proposed expansion for each candidate parent $p\in\mathcal P_t$.
The proposal specifies an operation $o_t(p)$ and any required reference solutions.
The input $x_t(p)$ combines the parent's current expansion context with its LLM potential rating.
Because each parent has one proposal, selecting a parent also selects that expansion.
The context is updated as evolution proceeds, and the operation is represented as a categorical input.
Operations and reference selection depend on the execution system; Appendix~\ref{app:details} describes the MLEvolve instance.

\paragraph{Frozen reference and scale.}
Historical and current inputs must use the same score normalization so that their features and gains remain comparable as evolution proceeds.
Let $\mathcal S_0$ be the multiset of scores from valid initial drafts available before the first parent-selection decision.
The reference location and scale are fixed once using these scores:
\begin{equation}
    s_{\mathrm{ref}}=\operatorname{median}(\mathcal S_0),\qquad
    \kappa=\max\left\{\operatorname{IQR}(\mathcal S_0),\,
        0.05\operatorname{median}_{s\in\mathcal S_0}|s|,\,10^{-6}\right\}.
\end{equation}
Here $\operatorname{IQR}$ is the interquartile range, computed using linear interpolation for the quartiles.
The second and third terms prevent the scale from collapsing when initial scores have little spread or are close to zero.
Subsequent observations do not change either quantity, so new results cannot rescale earlier observations.

\paragraph{Context features.}
The context vector summarizes the parent's current quality, how it was obtained, and what previous attempts reveal about further improvement.
An expansion attempt is complete once execution and any permitted debugging have reached a final outcome.
Let $N_{p,o}$ count completed attempts for parent $p$ and operation $o$, including failures.
Let $M_{p,o}$ count the valid attempts among them, and let $S_{p,o}$ sum their unnormalized child-minus-parent score gains.
The birth gain $\Delta_{\mathrm{birth}}(p)$ is the score difference between $p$ and the parent that generated it; it equals zero for roots.
The four features used in the shared context kernel are
\begin{equation}
\begin{aligned}
    z_1&=\tanh\!\left(\frac{s(p)-s_{\mathrm{ref}}}{\kappa}\right),
    &z_2&=\tanh\!\left(\frac{\Delta_{\mathrm{birth}}(p)}{\kappa}\right),\\
    z_3&=\tanh\!\left(\frac{S_{p,o}}{(M_{p,o}+1)\kappa}\right),
    &z_4&=\frac{\log(1+N_{p,o})}{1+\log(1+N_{p,o})}.
\end{aligned}
\end{equation}
These coordinates encode parent performance, birth gain, historical mean expansion gain with shrinkage, and expansion attempt count, respectively.
The transformations keep all four coordinates bounded, compressing large score differences and long attempt histories.
The additional denominator count in $z_3$ pulls the gain estimate toward zero when few valid attempts are available.
The last two features use the history of the same parent--operation pair.
All counts exclude pending or censored outcomes and retain the original proposal's attribution after debugging.
For the $i$th expansion, we record $x_i$ when the proposal is dispatched, before child $c_i$ is generated.
Its eventual gain $y_i$ becomes the regression target; subsequent results do not change this recorded input.

\paragraph{LLM potential.}
Experimental history may be sparse, so the LLM assessment provides an additional judgment of the parent's remaining improvement potential.
Each completed valid node receives an assessment $q(p)\in\{0,1,2\}$ when sufficient evidence is available.
The values $0$, $1$, and $2$ indicate no clear improvement evidence, plausible incremental improvement, and concrete evidence of substantial feasible improvement, respectively.
The assessor returns a missing value when the execution is invalid or the available evidence is insufficient.
It uses only the completed node's code, public training or validation diagnostics, task rules, and resource protocol.
Private test scores and future experimental results are excluded from this assessment.
We use the centered potential rating $r(p)=q(p)-1$, assigning $r(p)=0$ when the assessment is unavailable.
The assessment enters allocation when the completed node is subsequently considered as a parent; experimental gains provide the regression targets.

\paragraph{Root assignment.}
Root identity records shared derivation, allowing the model to relate descendants that may retain common structures or training procedures.
Each initial draft serves as a root, and descendants inherit its identifier through their primary parents.
Fusion retains its primary parent's root identifier, while aggregation establishes a new root.

\subsection{Covariance Structure and Prior Parameters}
\label{app:kernel}

The covariance combines similarity in expansion context, shared derivation, and uncertainty about the contribution of the LLM rating.
We collect these inputs as $x=(z,o,r,b,v)$, where $b$ is the root identifier and $v=(s(p)-s_{\mathrm{ref}})/\kappa$ is standardized parent performance.
For a current candidate parent $p$, the operation coordinate in $x_t(p)$ is $o=o_t(p)$.
The root kernel uses $v$ to distinguish descendants whose performance has diverged.
Unlike the bounded context coordinate $z_1=\tanh(v)$, this coordinate retains large performance differences without compression.

As in Section~\ref{sec:surrogate}, we write $f(x)=\theta r+g(x)$, separating the rating contribution from the remaining variation in expected gains.
We assign $\theta\sim\mathcal N(\mu_\theta,\sigma_\theta^2)$ and an independent prior $g\sim\mathcal{GP}(0,k_{\mathrm{context}}+k_{\mathrm{root}})$.
The shared coefficient contributes mean $\mu_\theta r$ and covariance $\sigma_\theta^2rr'$, giving Equations~\ref{eq:mean} and~\ref{eq:kernel} after integration over $\theta$.

Both component kernels use distance to reduce covariance as candidates become less similar.
For Euclidean inputs $w,w'$ and length scale $\ell>0$, define the Mat\'ern-$3/2$ correlation~\citep[Equation~(4.17)]{rasmussen2006gpml} as
\begin{equation}
    M_{3/2}(w,w';\ell)=
    \left(1+\frac{\sqrt3\|w-w'\|_2}{\ell}\right)
    \exp\!\left(-\frac{\sqrt3\|w-w'\|_2}{\ell}\right).
\end{equation}
The length scale controls how quickly correlation decreases with distance between the inputs.
Let $\sigma_f$ and $\tau$ denote the context and root amplitudes, with respective length scales $\ell$ and $\ell_b$.
Similar parents may respond differently to different operations, so the context kernel also compares their proposed operations.
The factor $\gamma\in[0,1]$ specifies the relative covariance for different operations, compared with matching operations at the same context distance.
The two component kernels are
\begin{align}
    k_{\mathrm{context}}(x,x')&=\sigma_f^2 M_{3/2}(z,z';\ell)
        \bigl[\gamma+(1-\gamma)\mathbf1\{o=o'\}\bigr],\label{eq:state-kernel}\\
    k_{\mathrm{root}}(x,x')&=\tau^2\mathbf1\{b=b'\}M_{3/2}(v,v';\ell_b).\label{eq:root-kernel}
\end{align}
Here $\mathbf1\{\cdot\}$ equals one when its condition holds and zero otherwise.
The context kernel uses only $(z,o)$, the root kernel uses only $(b,v)$, and the assessment covariance term uses only $r$.
Thus, nearby context vectors can share evidence across roots, with covariance multiplied by $\gamma$ when operations differ.
The root term adds covariance only for a shared root, and this contribution decreases as the parents' performance diverges.

\subsection{Posterior Inference and Sampling}
\label{app:inference}

\paragraph{Hyperparameter fitting.}
As valid observations accumulate, we estimate the context length scale, context amplitude, and observation-noise level by maximum a posteriori fitting of their logarithms, $\eta=(\log\ell,\log\sigma_f,\log\sigma_n)^\top\in\mathbb R^3$.
Let $X$ collect the $n$ observed expansion inputs, $\mathbf y\in\mathbb R^n$ their normalized gains, and $K_\eta\in\mathbb R^{n\times n}$ their kernel matrix.
Let $\eta_0$ denote the prior center in log-hyperparameter space. Writing $A_\eta=K_\eta+\sigma_n^2I_n$ and $\mathbf e=\mathbf y-\mu_0(X)$, the objective is
\begin{equation}
    \mathcal L(\eta)=\tfrac12\mathbf e^\top A_\eta^{-1}\mathbf e
        +\tfrac12\log|A_\eta|+\tfrac n2\log(2\pi)
        +\tfrac12\|\eta-\eta_0\|_2^2.
\end{equation}
The first three terms are the negative log marginal likelihood, measuring how the model accounts for the observed gains.
The final term is a Gaussian prior penalty that regularizes $\eta$ around $\eta_0$.
The root parameters and the prior parameters of $\theta$ remain fixed during fitting; conditioning on outcomes still updates the inferred rating contribution.
Posterior uncertainty is conditional on the fitted shared-kernel hyperparameters rather than integrated over them.

\paragraph{Posterior conditioning and sampling.}
Conditioning uses completed expansions to update the predicted gains of the current candidate parents.
At decision time $t$, let $X_t$ collect the current inputs of the $m$ candidate parents in $\mathcal P_t$.
The arrays $X$ and $X_t$ are ordered collections of $n$ historical and $m$ current inputs, respectively.
Each input is a tuple $(z,o,r,b,v)$ containing numerical and categorical coordinates; operation and root labels enter the kernel through equality tests.
For ordered input collections $U,V$, the matrix $K(U,V)$ has entries $[K(U,V)]_{ij}=k(u_i,v_j)$, and $\mu_0(U)$ stacks the prior means.
With $A=K(X,X)+\sigma_n^2I_n\in\mathbb R^{n\times n}$, the posterior moments of normalized gains are
\begin{align}
    \boldsymbol\mu_t^{f}&=\mu_0(X_t)+K(X_t,X)A^{-1}[\mathbf y-\mu_0(X)],\\
    \mathbf C_t&=K(X_t,X_t)-K(X_t,X)A^{-1}K(X,X_t).
\end{align}
Thus $\boldsymbol\mu_t^{f}\in\mathbb R^{m}$ and $\mathbf C_t\in\mathbb R^{m\times m}$; all posterior vectors and matrices use the same ordering of candidate parents in $\mathcal P_t$.
The cross-covariance $K(X_t,X)\in\mathbb R^{m\times n}$ determines how the $n$ observed gains inform the $m$ current predictions.
For a single observation, a gain above its prior expectation raises predictions at inputs with positive prior covariance; a below-expectation gain lowers them.
Thus, even a positive observed gain can reduce predicted gains elsewhere if it falls below expectation.

Selection compares expected child scores, so we first restore the original score units and then add each parent's measured score.
Let $\mathbf s_t$ collect the measured parent scores and $\mathbf Q_t$ the expected child scores, with $(\mathbf s_t)_p=s(p)$ and $(\mathbf Q_t)_p=Q_t(p)$.
The child-score posterior in Equation~\ref{eq:child-posterior} then has moments
\begin{equation}
    \boldsymbol\mu_t=\mathbf s_t+\kappa\boldsymbol\mu_t^{f},\qquad
    \boldsymbol\Sigma_t=\kappa^2\mathbf C_t.
\end{equation}
To compare candidates while preserving their posterior dependence, we transform a vector of independent standard normal draws into one joint score sample:
\begin{equation}
    \widetilde{\mathbf Q}_t=\boldsymbol\mu_t+L_t\boldsymbol\xi,\qquad
    \boldsymbol\xi\sim\mathcal N(0,I_{m}),\qquad
    L_tL_t^\top=\boldsymbol\Sigma_t.
    \label{eq:ts-components}
\end{equation}
Here $L_t\in\mathbb R^{m\times m}$ and $\boldsymbol\xi,\widetilde{\mathbf Q}_t\in\mathbb R^{m}$, so one joint draw assigns a sampled expected child score to each candidate.
Multiplication by $L_t$ produces the required covariance $\boldsymbol\Sigma_t$ between sampled scores; the parent with the largest sampled score is selected.
Posterior inference uses Cholesky solves with diagonal jitter for numerical stability.
Joint sampling uses a symmetric eigendecomposition, clipping only negative eigenvalues attributable to numerical roundoff.
Sampling targets expected child quality, so it adds no independent observation noise to the latent posterior covariance.

\subsection{Outcome Handling and Model Updates}
\label{app:feedback}

To keep training examples consistent with the selection decision, each observed gain is paired with the input recorded before its expansion began.
Only candidates that pass the task checks and yield a finite evaluation metric are admitted to the solution graph.
A completed valid expansion contributes one normalized gain observation to the training set.
Valid negative gains are retained, and new valid observations update the posterior; hyperparameters are fitted according to Appendix~\ref{app:inference}.
Completed failed attempts contribute to the attempt-history feature but receive no numerical quality label.
Pending and budget-censored attempts remain outside the completed history and do not supply regression targets.
When debugging resolves a proposal, its final outcome retains the original proposal's parent, operation, and recorded expansion context.
Parallel execution follows the execution system's pending policy; the GP uses only completed feedback without synthetic pending outcomes.

\paragraph{Modeling scope.}
The acquisition targets expected child quality conditional on a valid outcome.
It does not explicitly model failure probability, execution cost, or longer-term returns.
Future work could extend the model and acquisition rule to account for failure probability and the remaining experimental budget.

\subsection{Examples from Recorded Trajectories}
\label{app:historical-examples}

The following cases illustrate the similarities represented by the context and root kernels, followed by recorded examples of posterior updating.

\paragraph{Refinements inherited from one initial solution.}
\label{app:root-examples}
In NOMAD transparent-conductor prediction, one initial solution used a multilayer perceptron (MLP) with crystal pair-distance features to jointly predict formation energy and bandgap.
Its descendants retained this representation while refining the training procedure.
Validation used root mean squared logarithmic error (RMSLE), averaged across the two targets.
Standardizing the log-transformed targets during training reduced the recorded validation RMSLE from 0.06051 to 0.05731.
A subsequent three-seed ensemble reduced it further to 0.05606 on the same validation split, grouped by crystal space group.
The validation metric and partition remained fixed across these refinements.
This lineage illustrates how an initial model can define a continuing training direction, motivating covariance between gains within a root.
Root identity follows derivation rather than model class, so separately initialized MLPs would remain distinct roots.

\paragraph{Similar contexts across roots.}
\label{app:context-examples}
In New York City Taxi Fare Prediction, two parents from different roots combined a meter-based fare estimate with boosted-tree residual prediction.
Their validation root mean squared errors were 3.0507 and 3.0545, and both had small positive birth gains and no completed local refinement attempts.
Their recorded context vectors differed by only 0.0027 in Euclidean distance, and both proposed the improvement operation.
Favoring recent training examples improved the first parent's recorded error to 3.0407; filtering implausible unit fares from training improved the second's to 3.0224.
Thus, similar performance and refinement histories accompanied remaining improvement opportunities in distinct roots, although the successful modifications addressed different data limitations.

\paragraph{Distinct refinement directions in image classification.}
Different initial solutions on the same task can retain distinct modeling choices, motivating separate roots.
Leaf Classification provides an example with two independently initialized solutions.
One combined Gaussian class densities for margin, shape, and texture features, whereas another added a frozen SigLIP2 image-encoder view.
Both used five outer cross-validation folds, with fusion weights and temperature calibration selected through four inner folds.
In the first lineage, retaining 64 rather than 32 principal components per feature block reduced recorded log loss from 0.0340 to 0.0216.
In the second, restricting calibration temperature to values of at least one reduced recorded log loss from 0.0274 to 0.0102.
These refinements preserved the parents' feature views while addressing feature truncation and overconfident calibration, respectively.
All three examples illustrate refinement histories using internal validation feedback recorded during evolution.

\paragraph{Recorded posterior responses.}
These examples show how an observed gain changes the model's predictions, beyond the structural similarities illustrated above.
The first target-standardization refinement in NOMAD also provides direct evidence of inference through the root component.
Its normalized gain was 1.0571, exceeding the prior expectation of 0.2500 by 0.8071.
The root contribution below is the part of the predicted normalized gain associated with $k_{\mathrm{root}}$.
At the observed parent's standardized performance, the inferred root contribution increased from zero to 0.5380, while its variance decreased from 2.2500 to 0.7500.
At performance coordinates two normalized units away, the same root's mean contribution increased only to 0.0752.
The corresponding contributions for other roots remained unchanged, although their total predictions could respond through other kernel terms.
These recorded component posteriors agree with Gaussian conditioning and illustrate the performance-local nature of root sharing.

The Leaf Classification case illustrates why an improvement can nevertheless lower predictions for another candidate.
The image-augmented lineage subsequently increased the retained principal components from 32 to 64, reducing log loss from 0.010208 to 0.009389.
Despite this improvement, the normalized gain of 0.2463 fell below the GP's preceding expectation of 0.8419.
An unchanged candidate in the Gaussian-only lineage consequently had its predicted normalized gain reduced from 0.6247 to 0.5988.
This update followed a single additional observation, with the previous observations, candidate input, normalization, and hyperparameters held fixed.
Reconditioning the recorded posterior reproduced the change, using a positive conditional cross-covariance of 0.1292.
Because the roots differed and the observed input had a neutral rating, only $k_{\mathrm{context}}$ contributed to their direct prior covariance.
The conditional cross-covariance is determined by the full model and preceding observations.

\section{Implementation Details}
\label{app:details}
\label{app:experimental-protocol}

We implement \ours within the MLEvolve framework~\citep{du2026mlevolve}, whose agents generate, execute, and evaluate candidate solutions.
The framework maintains the solution graph and determines the available expansion operations; \ours uses completed experimental feedback to allocate these expansion opportunities.
The surrogate representation and inference procedures are specified in Appendix~\ref{app:model-details}.

\subsection{Evolution and Execution}

\paragraph{Candidate construction and execution.}
Evolution begins with three initial drafts, each defining a root in the solution graph.
At an allocation decision, eligible parents are evaluated solutions that remain available for expansion under the framework's validity and branching rules.
For each parent, MLEvolve specifies one feasible operation: improvement of the current solution, evolution informed by its refinement history, or fusion with reference solutions.
Any fusion references are determined before allocation.
Each parent in $\mathcal P_t$ therefore identifies a concrete proposed expansion, so selecting $p_t$ also fixes the operation and its reference solutions.
The corresponding generation agent carries out this expansion, preserving the proposal on which the allocation decision was based.
Initial drafting, debugging, and aggregation follow MLEvolve's scheduling rules and are handled separately from this parent-selection step.

\paragraph{Feedback and potential assessment.}
Allocation uses only information available before the selected expansion is executed.
A completed valid expansion supplies an observed gain, and the review of its solution also assesses the remaining feasible improvement potential.
The assessment uses the solution, public training or validation diagnostics, task requirements, and the stated resource budget.
It is retained for subsequent parent selection, so evaluating the candidate set does not require a new language-model assessment of every parent.
Private test scores and future outcomes are excluded from this feedback.
Appendix~\ref{app:representation} defines the three potential levels and the neutral treatment of missing assessments; Appendix~\ref{app:feedback} specifies how failed, pending, and budget-censored attempts are handled.

\subsection{Experimental Configuration}

\paragraph{Task coverage and computational budgets.}
All methods are evaluated on the same 15 AlphaEvolve mathematical tasks and 22 MLE-bench Lite competitions, listed in Tables~\ref{tab:alphaevolve-main} and~\ref{tab:mlebench-main}, respectively.

For AlphaEvolve, we run each method and task with seeds 42, 43, and 44. Each run has a 4-hour active-time budget, a maximum of 500 evolution steps, and a 1{,}000-second execution cap per candidate. Each run starts with three initial drafts and uses 21 CPUs across three concurrent search slots.

Each MLE-bench Lite run has a 12-hour allocation and uses three search workers sharing one NVIDIA A100 and 16 CPUs.
These are budgets for the complete evolutionary run; the number of evaluated candidates depends on the time required to generate and execute individual solutions.

\paragraph{Language model and execution conditions.}

The AlphaEvolve and MLE-bench Lite three-seed experiments specify GPT-6-luna through Codex with medium reasoning effort for solution generation and feedback. AlphaEvolve uses CPU nodes assigned individually on the same cluster.

On AlphaEvolve, MLEvolve retains its original scheduling and memory prompts. Greedy and Agent-rating use the same scheduling and memory prompts as \ours{} and prefer parents without an expansion in progress. The three-seed comparison in Table~\ref{tab:alphaevolve-mcgs-topk} includes MCGS/Top-$k$, which adapts MLEvolve's parent-selection rule to the scheduling and memory-prompt settings of \ours{}.

The main and ablation comparisons comprise 540 AlphaEvolve runs across methods, tasks, and seeds, sharing 45 \ours{} runs. Each task score is evaluated by its verifier.

\subsection{Three-Seed MLE-bench Lite Protocol}
\label{app:mlebench-three-seed}

We evaluate \ours{}, MLEvolve, Greedy, and Agent-rating on all 22 competitions with seeds 42, 43, and 44. This gives 66 runs per method and 264 in total, using the stateful Codex implementation of MLEvolve.

All four methods use the same review and data-leakage checks, cold-start guidance, and global memory. Potential assessment is enabled for \ours{} and Agent-rating. Generation, feedback, and auxiliary model calls use the model and reasoning effort specified above.

The runs use the public and private splits and official grader from MLE-bench revision \texttt{507f92e}. Search and ensemble construction use public training data and local validation. The finalizer chooses the latest structurally valid ensemble, with the best available candidate by local validation as a fallback. The submission is frozen before private grading.

\subsection{Evaluation and Reporting}

\paragraph{MLE-bench Lite.}
Internal validation feedback guides evolution, while the final submission is graded on the benchmark's held-out test data.
Medals are determined from this held-out score using the competition-specific leaderboard thresholds supplied by MLE-bench~\citep{chan2025mlebench}.
A score equal to a threshold qualifies for that medal, and each  run receives the highest medal for which it qualifies.
For a given seed, let $N_{\mathrm{gold}}$ be the number of tasks earning gold and $N_{\mathrm{bronze+}}$ the number earning at least bronze, including silver and gold.
The gold rate and medal rate are $100\,N_{\mathrm{gold}}/22$ and $100\,N_{\mathrm{bronze+}}/22$, respectively.
Both rates use the full set of 22 competitions as the denominator, so each task contributes equally to the aggregate evaluation.
Table~\ref{tab:mlebench-main} reports the means and sample standard deviations of these rates across the three seeds. Equivalently, the mean rates are the percentages of the 66 runs that earn gold or a medal. We compute each task's mean and sample standard deviation in its original units from the stored official scores.

\paragraph{AlphaEvolve.}

We report the mean and sample standard deviation of verifier-evaluated final objective values over three seeds in their original task units and optimization directions.
For allocation, minimization objectives are negated to obtain the higher-is-better utility used in Section~\ref{sec:method}; this transformation does not change the reported values.
Task-level ranks are computed from unrounded scores, with values within an absolute tolerance of $10^{-10}$ treated as ties and assigned their mean rank.

We compute ranks among the four allocation policies in Table~\ref{tab:alphaevolve-main} and separately among the nine methods in Figure~\ref{fig:alphaevolve-ablation-three-seed}. Within each comparison, we rank each task and seed separately and average over all 45 task--seed pairs.
This rank-based aggregation gives each task equal weight without averaging objectives with different units or scales.

Bold marks the best task mean within the corresponding comparison, including ties. Paired wins, ties, and losses compare scores within each task and seed.

\section{Convergence Analysis}
\label{sec:kissing-case-study}
This analysis uses the single-seed runs described in Appendix~\ref{app:alphaevolve-single-seed}.
AlphaEvolve~\citep{novikov2025alphaevolve} uses the kissing number problem for its ablation analysis.
Following this choice, we select the 11-dimensional instance as a representative case study from our suite of 15 mathematical tasks.
The objective is to maximize the number of non-overlapping unit spheres that can touch a central unit sphere.
To complement this task-level view, we track the average rank across all 15 tasks: at each time, we rank the six methods by their best observed score on each task, then average these ranks with equal task weights.
This aggregate captures relative performance without introducing a task-specific score normalization.

\begin{figure}[!t]
    \centering
    \includegraphics[width=\linewidth]{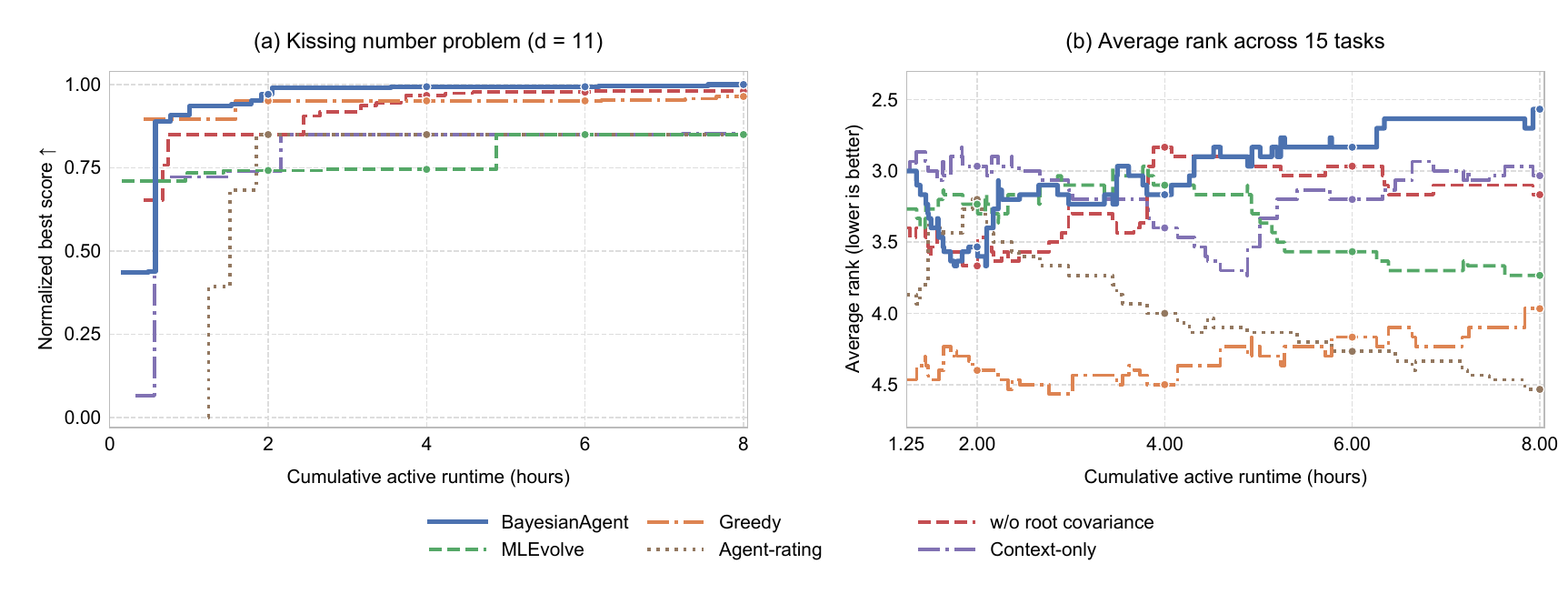}
    \caption{\textbf{Convergence behavior on a representative task and across the mathematical task suite.}
    \textbf{(a)} Best observed verifier score on the 11-dimensional kissing number problem, normalized as $(s-88)/(394-88)$ using the minimum initial score and maximum final score across the six methods; higher is better.
    \textbf{(b)} Mean rank among all six methods across 15 tasks; lower ranks are better and appear higher on the axis.
    Ties within $10^{-10}$ in the original objective units receive average ranks.
    The rank curves begin at 1.25 hours, when all task--method pairs have a valid observation.
    Both panels use cumulative active runtime, with steps at recorded updates and circles at two-hour intervals.}
    \label{fig:convergence-analysis}
\end{figure}

Figure~\ref{fig:convergence-analysis}(a) shows that \ours makes rapid early progress on the kissing number problem and achieves further gains as evolution proceeds.
After two hours, it reaches a verifier score of 385, already exceeding Greedy's final score of 383.
It finishes at 394, ahead of the w/o root covariance variant at 388, Context-only at 349, and MLEvolve and Agent-rating at 348.
Figure~\ref{fig:convergence-analysis}(b) shows a complementary trend across the full task suite.
Although the methods exchange positions early in evolution, \ours maintains the best average rank from approximately five hours onward and finishes at 2.57, followed by Context-only at 3.03 and the w/o root covariance variant at 3.17.
Together, these trajectories show that \ours achieves the best final performance among the evaluated settings on the kissing-number case study and the best final average rank across the 15-task suite.

\clearpage
\section{Three-Seed AlphaEvolve Results}
\label{app:alphaevolve-three-seed}

\subsection{Paired Comparisons}

Table~\ref{tab:alphaevolve-paired-tasks} reports paired score differences from MLEvolve in each task's original units. \ours{} has the best average rank among the four allocation policies in each seed, with ranks of 1.73, 1.87, and 2.27, respectively. On the 11-dimensional kissing-number task, it reaches 286, 412, and 438, respectively.

\begin{table}[!htbp]
\centering
\caption{\textbf{Task-level paired differences from MLEvolve.}
For each task and seed, the score difference is signed so that positive values favor \ours.
Entries give its mean and sample standard deviation over three seeds in the original objective units.
W/T/L counts wins, ties, and losses with a tolerance of $10^{-10}$.}
\label{tab:alphaevolve-paired-tasks}
\footnotesize
\setlength{\tabcolsep}{4pt}
\begin{tabular}{lrrr}
\toprule
Task & Mean & Sample SD & W/T/L \\
\midrule
Hexagon packing & 0.001185 & 0.002038 & 2/0/1 \\
Circle packing (square) & 0.002532 & 0.004386 & 1/1/1 \\
Circle packing (rectangle) & \ensuremath{4.2\!\times\!10^{-10}} & \ensuremath{3.9\!\times\!10^{-10}} & 2/1/0 \\
Heilbronn (convex) & 0.000235 & 0.002059 & 2/0/1 \\
Heilbronn (triangle) & 0.000768 & 0.002097 & 1/1/1 \\
Kissing number ($d=11$) & 86.3 & 190.5 & 2/0/1 \\
Sums and differences 1 & 0.000758 & 0.000983 & 2/1/0 \\
Sums and differences 2 & 0.000609 & 0.001421 & 1/1/1 \\
Uncertainty inequality & \ensuremath{1.2\!\times\!10^{-13}} & \ensuremath{2.3\!\times\!10^{-13}} & 0/3/0 \\
First autocorrelation & -0.004515 & 0.003638 & 0/0/3 \\
Third autocorrelation (var.) & 0.005991 & 0.004252 & 3/0/0 \\
Third autocorrelation & -0.006498 & 0.013590 & 2/0/1 \\
Second autocorrelation & 0.013174 & 0.011645 & 3/0/0 \\
Max-to-min distance ratio & \ensuremath{5.3\!\times\!10^{-15}} & \ensuremath{4.7\!\times\!10^{-15}} & 0/3/0 \\
Minimum overlap & -0.000125 & 0.001328 & 1/0/2 \\
\bottomrule
\end{tabular}
\end{table}

\begin{table}[!htbp]
    \centering
    \caption{\textbf{Three-seed AlphaEvolve comparison with MCGS/Top-$k$.} We rank the three methods within each task and seed, assign mean ranks to ties within $10^{-10}$, and average over all 45 task--seed pairs.}
    \label{tab:alphaevolve-mcgs-topk}
    \small
    \begin{tabular}{lr}
        \toprule
        Method & Average rank ($\downarrow$) \\
        \midrule
        \rowcolor{aeOurs}
        \textbf{\ours{}} & \textbf{1.68} \\
        MLEvolve & 1.94 \\
        MCGS/Top-$k$ & 2.38 \\
        \bottomrule
    \end{tabular}
\end{table}

\FloatBarrier

\subsection{Ablation Controls and Task Scores}

In addition to the controls described in Section~\ref{sec:ablations}, \textbf{Root-only} retains only the common-root kernel and uses a zero prior mean. \textbf{Zero-mean, full kernel} sets $\mu_\theta=0$ while retaining the context, root, and assessment covariance terms, including $\sigma_\theta^2rr'$. \textbf{W/o LLM-potential terms} removes both the assessment mean and covariance while retaining the context and root kernels. Solution reviews remain enabled. These variants retain joint Thompson sampling.

Tables~\ref{tab:alphaevolve-ablation-three-seed}--\ref{tab:alphaevolve-acquisition} give the task scores.

\begin{table}[!htbp]
\centering
\caption{\textbf{Covariance and posterior-mean controls.} Entries give the mean verifier score over seeds 42, 43, and 44, with the sample standard deviation in parentheses below. Arrows indicate the preferred direction. Bold marks the best task mean using unrounded values, with ties within $10^{-10}$. Bold and average ranks refer to the same nine-method comparison over all 45 task--seed pairs; repeated reference columns are counted once.}
\label{tab:alphaevolve-ablation-three-seed}
\footnotesize
\renewcommand{\arraystretch}{1.12}
\setlength{\tabcolsep}{3pt}
\sbox0{\begin{tabular}{lc >{\columncolor{aeOurs}}r rrr}
\toprule
Task & & \shortstack{\ours{}} & \shortstack{w/o\\root covariance} & \shortstack{Context-only} & \shortstack{Posterior\\mean} \\
\midrule
Hexagon packing & $\downarrow$ & \shortstack[r]{3.931683\\(0.004612)} & \shortstack[r]{3.935834\\(0.015224)} & \shortstack[r]{3.967091\\(0.042561)} & \shortstack[r]{3.933846\\(0.008239)} \\
Circle packing (square) & $\uparrow$ & \shortstack[r]{2.635983\\(\ensuremath{1.5\!\times\!10^{-8}})} & \shortstack[r]{\textbf{2.635983}\\(\ensuremath{1.3\!\times\!10^{-10}})} & \shortstack[r]{2.633137\\(0.004930)} & \shortstack[r]{2.635983\\(\ensuremath{9.4\!\times\!10^{-9}})} \\
Circle packing (rectangle) & $\uparrow$ & \shortstack[r]{\textbf{2.365832}\\(\ensuremath{6.4\!\times\!10^{-10}})} & \shortstack[r]{2.365832\\(\ensuremath{9.7\!\times\!10^{-11}})} & \shortstack[r]{2.358520\\(0.012666)} & \shortstack[r]{2.350086\\(0.027274)} \\
Heilbronn (convex) & $\uparrow$ & \shortstack[r]{0.029563\\(0.000702)} & \shortstack[r]{0.030381\\(0.000501)} & \shortstack[r]{0.030775\\(0.000195)} & \shortstack[r]{0.030130\\(0.001009)} \\
Heilbronn (triangle) & $\uparrow$ & \shortstack[r]{0.036251\\(0.000483)} & \shortstack[r]{0.036274\\(0.000443)} & \shortstack[r]{\textbf{0.036530}\\(\ensuremath{7.7\!\times\!10^{-17}})} & \shortstack[r]{\textbf{0.036530}\\(\ensuremath{2.8\!\times\!10^{-13}})} \\
Kissing number ($d=11$) & $\uparrow$ & \shortstack[r]{378.7\\(81.3)} & \shortstack[r]{296.7\\(206.6)} & \shortstack[r]{352.3\\(126.5)} & \shortstack[r]{294.0\\(142.0)} \\
\addlinespace[3pt]
Sums and differences 1 & $\uparrow$ & \shortstack[r]{1.110302\\(0.000983)} & \shortstack[r]{1.111095\\(0.002687)} & \shortstack[r]{\textbf{1.113460}\\(0.004465)} & \shortstack[r]{1.111788\\(0.002818)} \\
Sums and differences 2 & $\uparrow$ & \shortstack[r]{1.109543\\(0.000000)} & \shortstack[r]{\textbf{1.119187}\\(0.009011)} & \shortstack[r]{1.109678\\(0.000234)} & \shortstack[r]{1.116170\\(0.005782)} \\
\addlinespace[3pt]
Uncertainty inequality & $\downarrow$ & \shortstack[r]{\textbf{0.352099}\\(\ensuremath{9.3\!\times\!10^{-15}})} & \shortstack[r]{\textbf{0.352099}\\(\ensuremath{5.2\!\times\!10^{-12}})} & \shortstack[r]{0.352165\\(0.000113)} & \shortstack[r]{0.352154\\(0.000095)} \\
First autocorrelation & $\downarrow$ & \shortstack[r]{1.520322\\(0.003144)} & \shortstack[r]{\textbf{1.519434}\\(0.004672)} & \shortstack[r]{1.520586\\(0.006628)} & \shortstack[r]{1.526471\\(0.017738)} \\
Third autocorrelation (var.) & $\downarrow$ & \shortstack[r]{\textbf{1.461999}\\(0.001455)} & \shortstack[r]{1.496422\\(0.049382)} & \shortstack[r]{1.467608\\(0.005660)} & \shortstack[r]{1.473296\\(0.001657)} \\
Third autocorrelation & $\downarrow$ & \shortstack[r]{\textbf{1.471759}\\(0.015281)} & \shortstack[r]{1.521555\\(0.055643)} & \shortstack[r]{1.513342\\(0.062771)} & \shortstack[r]{1.482600\\(0.019046)} \\
Second autocorrelation & $\uparrow$ & \shortstack[r]{0.883328\\(0.017220)} & \shortstack[r]{0.877588\\(0.008834)} & \shortstack[r]{0.875147\\(0.008390)} & \shortstack[r]{0.882584\\(0.020963)} \\
\addlinespace[3pt]
Max-to-min distance ratio & $\downarrow$ & \shortstack[r]{\textbf{12.889230}\\(\ensuremath{2.2\!\times\!10^{-15}})} & \shortstack[r]{\textbf{12.889230}\\(\ensuremath{9.5\!\times\!10^{-15}})} & \shortstack[r]{\textbf{12.889230}\\(\ensuremath{6.5\!\times\!10^{-15}})} & \shortstack[r]{\textbf{12.889230}\\(\ensuremath{4.2\!\times\!10^{-15}})} \\
Minimum overlap & $\downarrow$ & \shortstack[r]{0.381707\\(0.000671)} & \shortstack[r]{0.382297\\(0.000846)} & \shortstack[r]{0.381298\\(0.000002)} & \shortstack[r]{\textbf{0.381231}\\(0.000394)} \\
\midrule
Average rank & $\downarrow$ & \textbf{4.54} & 4.66 & 4.94 & 4.64 \\
\bottomrule
\end{tabular}}
\ifdim\wd0>\linewidth\resizebox{\linewidth}{!}{\usebox0}\else\usebox0\fi
\end{table}

\begin{table}[!htbp]
\centering
\caption{\textbf{Additional covariance and LLM-potential controls.} Entries give the mean verifier score over seeds 42, 43, and 44, with the sample standard deviation in parentheses below. Arrows indicate the preferred direction. Bold marks the best task mean using unrounded values, with ties within $10^{-10}$. Bold and average ranks refer to the same nine-method comparison over all 45 task--seed pairs; repeated reference columns are counted once.}
\label{tab:alphaevolve-components}
\footnotesize
\renewcommand{\arraystretch}{1.12}
\setlength{\tabcolsep}{3pt}
\sbox0{\begin{tabular}{lc >{\columncolor{aeOurs}}r rrr}
\toprule
Task & & \shortstack{\ours{}} & \shortstack{Root-only} & \shortstack{Zero-mean,\\full kernel} & \shortstack{w/o LLM-\\potential terms} \\
\midrule
Hexagon packing & $\downarrow$ & \shortstack[r]{3.931683\\(0.004612)} & \shortstack[r]{3.934839\\(0.005060)} & \shortstack[r]{3.932463\\(0.008009)} & \shortstack[r]{3.932155\\(0.005878)} \\
Circle packing (square) & $\uparrow$ & \shortstack[r]{2.635983\\(\ensuremath{1.5\!\times\!10^{-8}})} & \shortstack[r]{2.635983\\(\ensuremath{3.5\!\times\!10^{-8}})} & \shortstack[r]{2.635983\\(\ensuremath{1.4\!\times\!10^{-7}})} & \shortstack[r]{2.635983\\(\ensuremath{1.5\!\times\!10^{-9}})} \\
Circle packing (rectangle) & $\uparrow$ & \shortstack[r]{\textbf{2.365832}\\(\ensuremath{6.4\!\times\!10^{-10}})} & \shortstack[r]{2.365832\\(\ensuremath{5.2\!\times\!10^{-11}})} & \shortstack[r]{2.365304\\(0.000915)} & \shortstack[r]{2.365832\\(\ensuremath{3.9\!\times\!10^{-10}})} \\
Heilbronn (convex) & $\uparrow$ & \shortstack[r]{0.029563\\(0.000702)} & \shortstack[r]{0.029176\\(0.002091)} & \shortstack[r]{\textbf{0.030782}\\(0.000250)} & \shortstack[r]{0.030031\\(0.001160)} \\
Heilbronn (triangle) & $\uparrow$ & \shortstack[r]{0.036251\\(0.000483)} & \shortstack[r]{0.036409\\(0.000209)} & \shortstack[r]{0.036528\\(0.000003)} & \shortstack[r]{0.036228\\(0.000474)} \\
Kissing number ($d=11$) & $\uparrow$ & \shortstack[r]{378.7\\(81.3)} & \shortstack[r]{376.0\\(118.8)} & \shortstack[r]{447.3\\(98.5)} & \shortstack[r]{471.0\\(125.7)} \\
\addlinespace[3pt]
Sums and differences 1 & $\uparrow$ & \shortstack[r]{1.110302\\(0.000983)} & \shortstack[r]{1.109543\\(0.000000)} & \shortstack[r]{1.110360\\(0.001083)} & \shortstack[r]{1.112263\\(0.004008)} \\
Sums and differences 2 & $\uparrow$ & \shortstack[r]{1.109543\\(0.000000)} & \shortstack[r]{1.111994\\(0.004244)} & \shortstack[r]{1.109195\\(0.000603)} & \shortstack[r]{1.108799\\(0.001289)} \\
\addlinespace[3pt]
Uncertainty inequality & $\downarrow$ & \shortstack[r]{\textbf{0.352099}\\(\ensuremath{9.3\!\times\!10^{-15}})} & \shortstack[r]{0.352099\\(\ensuremath{1.4\!\times\!10^{-9}})} & \shortstack[r]{0.352099\\(\ensuremath{1.2\!\times\!10^{-9}})} & \shortstack[r]{\textbf{0.352099}\\(\ensuremath{6.2\!\times\!10^{-13}})} \\
First autocorrelation & $\downarrow$ & \shortstack[r]{1.520322\\(0.003144)} & \shortstack[r]{1.526929\\(0.018010)} & \shortstack[r]{1.535983\\(0.025056)} & \shortstack[r]{1.525577\\(0.020689)} \\
Third autocorrelation (var.) & $\downarrow$ & \shortstack[r]{\textbf{1.461999}\\(0.001455)} & \shortstack[r]{1.488917\\(0.022888)} & \shortstack[r]{1.465898\\(0.004091)} & \shortstack[r]{1.480220\\(0.030060)} \\
Third autocorrelation & $\downarrow$ & \shortstack[r]{\textbf{1.471759}\\(0.015281)} & \shortstack[r]{1.521251\\(0.045358)} & \shortstack[r]{1.524826\\(0.013632)} & \shortstack[r]{1.478329\\(0.022663)} \\
Second autocorrelation & $\uparrow$ & \shortstack[r]{0.883328\\(0.017220)} & \shortstack[r]{\textbf{0.886159}\\(0.009067)} & \shortstack[r]{0.871458\\(0.003932)} & \shortstack[r]{0.879272\\(0.012927)} \\
\addlinespace[3pt]
Max-to-min distance ratio & $\downarrow$ & \shortstack[r]{\textbf{12.889230}\\(\ensuremath{2.2\!\times\!10^{-15}})} & \shortstack[r]{\textbf{12.889230}\\(\ensuremath{9.9\!\times\!10^{-15}})} & \shortstack[r]{\textbf{12.889230}\\(0.000000)} & \shortstack[r]{\textbf{12.889230}\\(\ensuremath{9.9\!\times\!10^{-15}})} \\
Minimum overlap & $\downarrow$ & \shortstack[r]{0.381707\\(0.000671)} & \shortstack[r]{0.381443\\(0.000506)} & \shortstack[r]{0.381891\\(0.001241)} & \shortstack[r]{0.382061\\(0.001220)} \\
\midrule
Average rank & $\downarrow$ & \textbf{4.54} & 5.24 & 5.30 & 4.84 \\
\bottomrule
\end{tabular}}
\ifdim\wd0>\linewidth\resizebox{\linewidth}{!}{\usebox0}\else\usebox0\fi
\end{table}

\begin{table}[!htbp]
\centering
\caption{\textbf{Additional acquisition controls.} Entries give the mean verifier score over seeds 42, 43, and 44, with the sample standard deviation in parentheses below. Arrows indicate the preferred direction. Bold marks the best task mean using unrounded values, with ties within $10^{-10}$. Bold and average ranks refer to the same nine-method comparison over all 45 task--seed pairs; repeated reference columns are counted once.}
\label{tab:alphaevolve-acquisition}
\footnotesize
\renewcommand{\arraystretch}{1.12}
\setlength{\tabcolsep}{3pt}
\sbox0{\begin{tabular}{lc >{\columncolor{aeOurs}}r rr}
\toprule
Task & & \shortstack{\ours{}} & \shortstack{Independent-TS} & \shortstack{GP-UCB} \\
\midrule
Hexagon packing & $\downarrow$ & \shortstack[r]{3.931683\\(0.004612)} & \shortstack[r]{\textbf{3.930388}\\(0.005503)} & \shortstack[r]{3.934554\\(0.006753)} \\
Circle packing (square) & $\uparrow$ & \shortstack[r]{2.635983\\(\ensuremath{1.5\!\times\!10^{-8}})} & \shortstack[r]{2.635983\\(\ensuremath{3.0\!\times\!10^{-10}})} & \shortstack[r]{2.635981\\(0.000003)} \\
Circle packing (rectangle) & $\uparrow$ & \shortstack[r]{\textbf{2.365832}\\(\ensuremath{6.4\!\times\!10^{-10}})} & \shortstack[r]{2.365304\\(0.000915)} & \shortstack[r]{2.363892\\(0.003361)} \\
Heilbronn (convex) & $\uparrow$ & \shortstack[r]{0.029563\\(0.000702)} & \shortstack[r]{0.029631\\(0.001777)} & \shortstack[r]{0.029764\\(0.001078)} \\
Heilbronn (triangle) & $\uparrow$ & \shortstack[r]{0.036251\\(0.000483)} & \shortstack[r]{0.035571\\(0.001623)} & \shortstack[r]{0.036506\\(0.000041)} \\
Kissing number ($d=11$) & $\uparrow$ & \shortstack[r]{378.7\\(81.3)} & \shortstack[r]{391.3\\(125.2)} & \shortstack[r]{\textbf{490.7}\\(125.2)} \\
\addlinespace[3pt]
Sums and differences 1 & $\uparrow$ & \shortstack[r]{1.110302\\(0.000983)} & \shortstack[r]{1.112810\\(0.005699)} & \shortstack[r]{1.111251\\(0.002615)} \\
Sums and differences 2 & $\uparrow$ & \shortstack[r]{1.109543\\(0.000000)} & \shortstack[r]{1.110768\\(0.002121)} & \shortstack[r]{1.118359\\(0.015269)} \\
\addlinespace[3pt]
Uncertainty inequality & $\downarrow$ & \shortstack[r]{\textbf{0.352099}\\(\ensuremath{9.3\!\times\!10^{-15}})} & \shortstack[r]{0.352169\\(0.000110)} & \shortstack[r]{0.352099\\(\ensuremath{1.1\!\times\!10^{-7}})} \\
First autocorrelation & $\downarrow$ & \shortstack[r]{1.520322\\(0.003144)} & \shortstack[r]{1.532805\\(0.027939)} & \shortstack[r]{1.561625\\(0.054620)} \\
Third autocorrelation (var.) & $\downarrow$ & \shortstack[r]{\textbf{1.461999}\\(0.001455)} & \shortstack[r]{1.478568\\(0.024214)} & \shortstack[r]{1.482892\\(0.032513)} \\
Third autocorrelation & $\downarrow$ & \shortstack[r]{\textbf{1.471759}\\(0.015281)} & \shortstack[r]{1.564370\\(0.006387)} & \shortstack[r]{1.521541\\(0.007804)} \\
Second autocorrelation & $\uparrow$ & \shortstack[r]{0.883328\\(0.017220)} & \shortstack[r]{0.872549\\(0.007860)} & \shortstack[r]{0.872098\\(0.006803)} \\
\addlinespace[3pt]
Max-to-min distance ratio & $\downarrow$ & \shortstack[r]{\textbf{12.889230}\\(\ensuremath{2.2\!\times\!10^{-15}})} & \shortstack[r]{\textbf{12.889230}\\(\ensuremath{6.4\!\times\!10^{-15}})} & \shortstack[r]{\textbf{12.889230}\\(\ensuremath{5.3\!\times\!10^{-15}})} \\
Minimum overlap & $\downarrow$ & \shortstack[r]{0.381707\\(0.000671)} & \shortstack[r]{0.381706\\(0.001093)} & \shortstack[r]{0.382254\\(0.000626)} \\
\midrule
Average rank & $\downarrow$ & \textbf{4.54} & 5.30 & 5.52 \\
\bottomrule
\end{tabular}}
\ifdim\wd0>\linewidth\resizebox{\linewidth}{!}{\usebox0}\else\usebox0\fi
\end{table}

\FloatBarrier
\subsection{Expansion Failures and Execution Time}
\label{app:alphaevolve-execution}

We include timed ordinary expansions and debugging executions that complete within the four-hour AlphaEvolve search budget. An execution counts as a failure when its logged outcome is invalid. We give each task--seed run equal weight when estimating failure rates and the distribution of wall-clock candidate execution and scoring time.

\subsubsection{Main Comparison}

\begin{table}[!htbp]
    \centering
    \caption{\textbf{Failure rates and execution-time percentiles for the four allocation policies.}}
    \label{tab:alphaevolve-execution-baselines}
    \small
    \begin{tabular}{lrrrr}
        \toprule
        & & \multicolumn{3}{c}{Execution time (s)} \\
        \cmidrule(lr){3-5}
        Policy & Failure rate (\%) & P50 & P90 & P95 \\
        \midrule
        \rowcolor{aeOurs}
        \textbf{\ours{}} & \textbf{9.03} & 32.7 & 997.5 & 1{,}001.5 \\
        MLEvolve & 13.75 & 47.9 & 1{,}012.5 & 1{,}032.1 \\
        Greedy & 11.07 & 83.3 & 1{,}022.1 & 1{,}041.3 \\
        Agent-rating & 11.17 & 49.4 & 1{,}023.0 & 1{,}041.9 \\
        \bottomrule
    \end{tabular}
\end{table}

\begin{figure}[!htbp]
    \centering
    \caption{\textbf{Failure rates in the main comparison.}}
    \label{fig:alphaevolve-baseline-failure-rates}
    \includegraphics[width=0.84\linewidth]{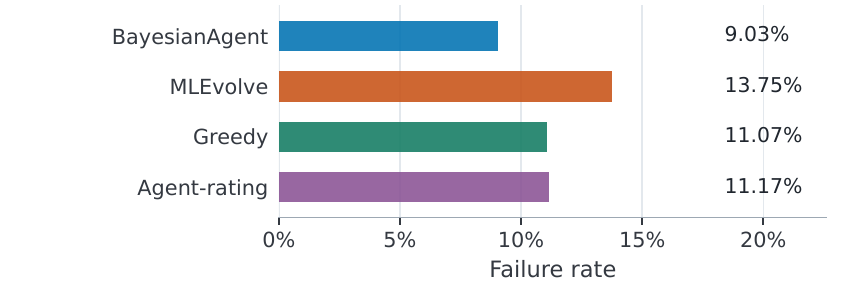}
\end{figure}

\begin{figure}[!htbp]
    \centering
    \caption{\textbf{Execution-time distributions in the main comparison.}}
    \label{fig:alphaevolve-baseline-execution-time}
    \includegraphics[width=0.84\linewidth]{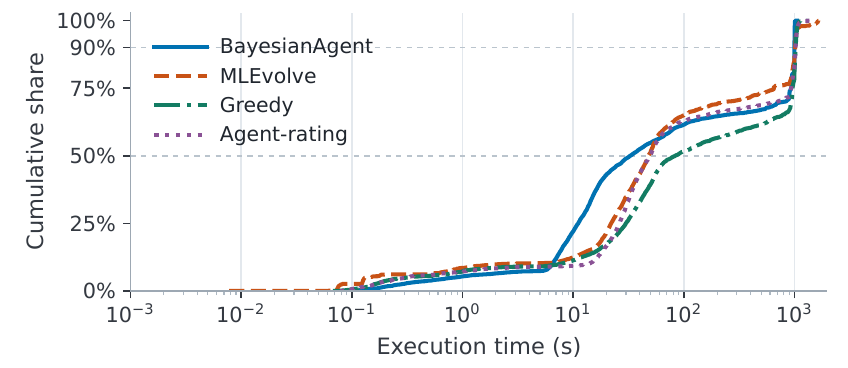}
\end{figure}

\clearpage
\subsubsection{Component Ablations}

\begin{table}[!htbp]
    \centering
    \caption{\textbf{Failure rates and execution-time percentiles for the component and acquisition controls.}}
    \label{tab:alphaevolve-execution-ablations}
    \small
    \begin{tabular}{lrrrr}
        \toprule
        & & \multicolumn{3}{c}{Execution time (s)} \\
        \cmidrule(lr){3-5}
        Policy & Failure rate (\%) & P50 & P90 & P95 \\
        \midrule
        \rowcolor{aeOurs}
        \textbf{\ours{}} & \textbf{9.03} & 32.7 & 997.5 & 1{,}001.5 \\
        W/o root covariance & 13.52 & 27.0 & 997.9 & 1{,}003.2 \\
        Context-only & 13.75 & 22.8 & 999.4 & 1{,}004.0 \\
        Posterior mean & 14.41 & 24.7 & 997.4 & 1{,}003.5 \\
        Root-only & 15.28 & 36.2 & 997.8 & 1{,}003.5 \\
        Zero-mean, full kernel & 12.83 & 24.3 & 997.9 & 1{,}004.2 \\
        W/o LLM-potential terms & 15.16 & 26.4 & 996.5 & 1{,}000.7 \\
        Independent-TS & 13.87 & 21.7 & 995.8 & 998.2 \\
        GP-UCB & 13.87 & 25.0 & 997.3 & 1{,}003.3 \\
        \bottomrule
    \end{tabular}
\end{table}

\begin{figure}[!htbp]
    \centering
    \caption{\textbf{Failure rates for the component and acquisition controls.}}
    \label{fig:alphaevolve-ablation-failure-rates}
    \includegraphics[width=0.84\linewidth]{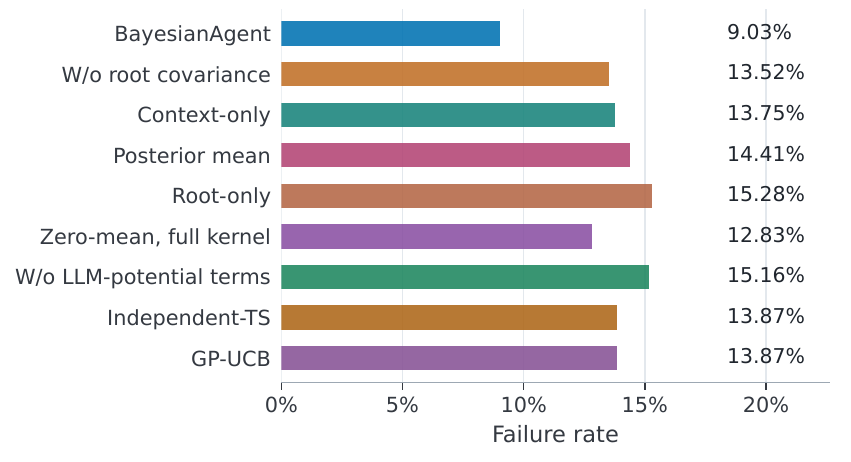}
\end{figure}

\begin{figure}[!htbp]
    \centering
    \caption{\textbf{Execution-time distributions for the covariance and posterior-mean controls.}}
    \label{fig:alphaevolve-covariance-execution-time}
    \includegraphics[width=0.84\linewidth]{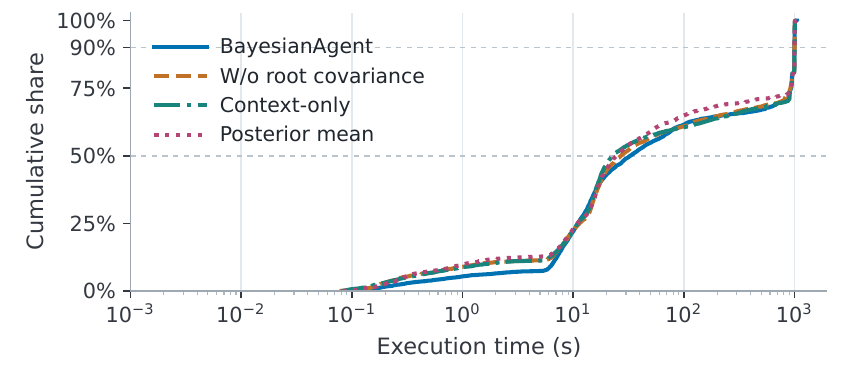}
\end{figure}

\begin{figure}[!htbp]
    \centering
    \caption{\textbf{Execution-time distributions for the additional covariance and LLM-potential controls.}}
    \label{fig:alphaevolve-scoring-execution-time}
    \includegraphics[width=0.84\linewidth]{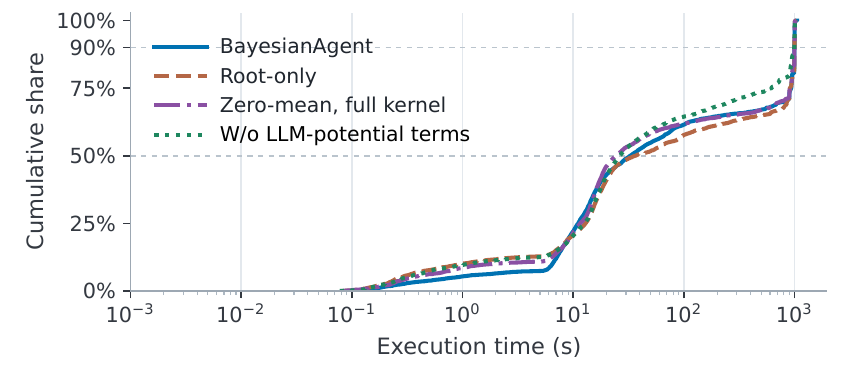}
\end{figure}

\begin{figure}[!htbp]
    \centering
    \caption{\textbf{Execution-time distributions for the additional acquisition controls.}}
    \label{fig:alphaevolve-acquisition-execution-time}
    \includegraphics[width=0.84\linewidth]{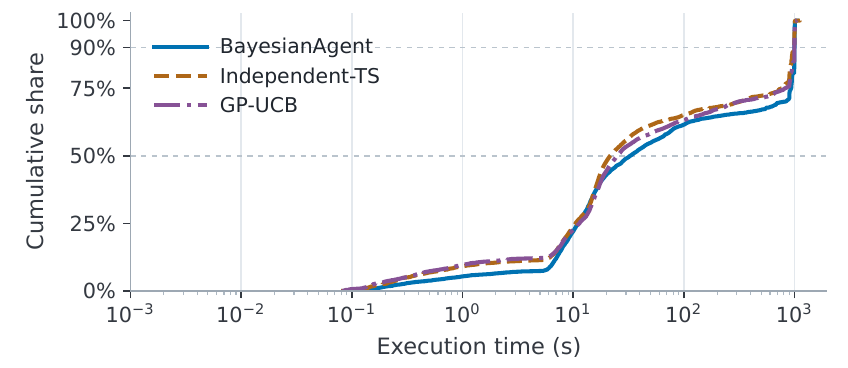}
\end{figure}

\clearpage
\section{Single-Seed AlphaEvolve Results}
\label{app:alphaevolve-single-seed}

The single-seed experiments used one run per method and task, with Muse Spark 1.3 as the specified model, an 8-hour CPU budget, at most 500 evolution steps, and a 1{,}000-second execution cap per candidate.

\paragraph{Main results.}
Table~\ref{tab:alphaevolve-single-seed} reports results on the 15 mathematical optimization tasks.
\ours{} achieves the best average rank of \textbf{1.83}, compared with 2.47 for MLEvolve, 2.63 for Greedy, and 3.07 for Agent-rating.
It obtains the best score among the four policies on \textbf{9 of 15 tasks}, comprising eight outright wins and one shared tie on the uncertainty inequality.
These wins span packing, additive combinatorics, autocorrelation, and overlap objectives, rather than being confined to a single problem type.
For example, on the 11-dimensional kissing-number task, \ours{} reaches 394, compared with 348 for MLEvolve, 383 for Greedy, and 348 for Agent-rating.

\begin{table}[!t]
    \centering
    \caption{\textbf{single-seed results on the 15 AlphaEvolve tasks.}
    Tasks are grouped by problem type. Arrows indicate the preferred direction;
    bold marks the best score among the compared methods, including ties.
    Average ranks compare the four methods over all 15 tasks using unrounded
    scores; ties within $10^{-10}$ receive mean ranks.}
    \label{tab:alphaevolve-single-seed}
    \small
    \renewcommand{\arraystretch}{1.16}
    \setlength{\tabcolsep}{4pt}
    \resizebox{0.8\linewidth}{!}{\begin{tabular}{lc >{\columncolor{aeOurs}}r rrr}
        \toprule
        \textbf{Task} & $\uparrow\!/\!\downarrow$ &
        \cellcolor{aeOursHead}\textbf{\ours{}} &
        \textbf{MLEvolve} & \textbf{Greedy} & \textbf{Agent-rating} \\
        \midrule
        \rowcolor{aeGroup}
        \multicolumn{6}{l}{\textbf{Geometric packing / regions}} \\
        Hexagon packing & $\downarrow$ & 3.944824 & 3.947878 & \textbf{3.940341} & 3.953391 \\
        Circle packing (square) & $\uparrow$ & \textbf{2.631092} & 2.611866 & 2.629294 & 2.630106 \\
        Circle packing (rectangle) & $\uparrow$ & \textbf{2.359120} & 2.348958 & 2.338491 & 2.356519 \\
        Heilbronn (convex) & $\uparrow$ & \textbf{0.030891} & 0.030802 & 0.030769 & 0.030542 \\
        Heilbronn (triangle) & $\uparrow$ & 0.036413 & \textbf{0.036528} & 0.036454 & 0.036235 \\
        Kissing number ($d=11$) & $\uparrow$ & \textbf{394} & 348 & 383 & 348 \\
        \midrule
        \rowcolor{aeGroup}
        \multicolumn{6}{l}{\textbf{Additive combinatorics}} \\
        Sums and differences 1 & $\uparrow$ & 1.110246 & 1.109949 & 1.113723 & \textbf{1.122740} \\
        Sums and differences 2 & $\uparrow$ & \textbf{1.120363} & 1.118903 & 1.112679 & 1.113825 \\
        \midrule
        \rowcolor{aeGroup}
        \multicolumn{6}{l}{\textbf{Autocorrelation / inequalities}} \\
        Uncertainty inequality & $\downarrow$ & \textbf{0.352099} & \textbf{0.352099} & \textbf{0.352099} & \textbf{0.352099} \\
        First autocorrelation & $\downarrow$ & \textbf{1.519079} & 1.532056 & 1.544900 & 1.544972 \\
        Third autocorrelation (var.) & $\downarrow$ & 1.485220 & 1.476867 & \textbf{1.471381} & 1.510232 \\
        Third autocorrelation & $\downarrow$ & 1.464716 & \textbf{1.461759} & 1.485251 & 1.482754 \\
        Second autocorrelation & $\uparrow$ & \textbf{0.890046} & 0.868407 & 0.886555 & 0.882910 \\
        \midrule
        \rowcolor{aeGroup}
        \multicolumn{6}{l}{\textbf{Ratio / overlap optimization}} \\
        Max-to-min distance ratio & $\downarrow$ & 12.903948 & \textbf{12.890873} & 12.890881 & 12.902929 \\
        Minimum overlap & $\downarrow$ & \textbf{0.381114} & 0.381597 & 0.382622 & 0.382367 \\
        \midrule
        \rowcolor{aeSummary}
        \textbf{Average rank} & $\downarrow$ &
        \cellcolor{aeOurs}\textbf{1.83} & 2.47 & 2.63 & 3.07 \\
        \bottomrule
    \end{tabular}}
\end{table}

\begin{figure}[!t]
    \centering
    \includegraphics[width=0.9\linewidth]{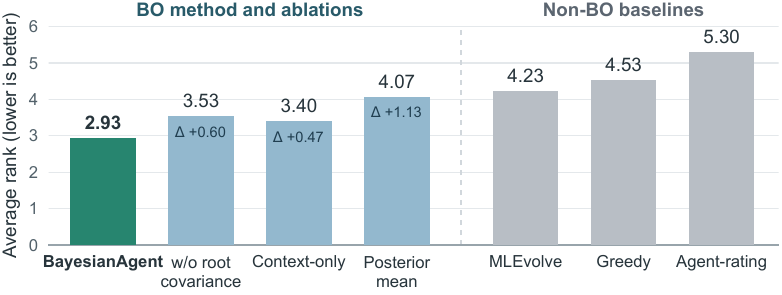}
    \caption{\textbf{single-seed AlphaEvolve ablations and non-BO baselines.}
    Bars show average within-task ranks over 15 tasks (lower is better), with all seven methods ranked jointly using unrounded scores and mean ranks for ties within $10^{-10}$.
    $\Delta$ denotes the rank increase over the full method.}
    \label{fig:alphaevolve-ablation}
\end{figure}

\paragraph{Ablations.}
Figure~\ref{fig:alphaevolve-ablation} ranks the full method, its ablations, and the three non-BO baselines jointly within each task.
The full method achieves the lowest average rank of \textbf{2.93}, compared with 3.53 without root covariance and 3.40 for Context-only.
Posterior-mean selection obtains 4.07, the largest rank increase among the ablations, despite leading on three tasks.
MLEvolve, Greedy, and Agent-rating obtain 4.23, 4.53, and 5.30, respectively.
Appendix~\ref{app:ablation-results} provides the detailed single-seed scores.
Appendix~\ref{sec:kissing-case-study} provides convergence analysis.

\clearpage
\section{Detailed Single-Seed AlphaEvolve Ablation Results}
\label{app:ablation-results}

Table~\ref{tab:alphaevolve-ablation} gives the task-level scores underlying Figure~\ref{fig:alphaevolve-ablation}.
The two panels separate the BO method and its ablations from the non-BO baselines, with the full method repeated as a reference.
All average ranks use the same seven-method comparison; the repeated reference is counted only once.

\begin{table}[!htbp]
    \centering
    \caption{\textbf{Detailed single-seed AlphaEvolve scores for the ablation comparison.}
    Scores are the best verifier-evaluated values in the shared experiment snapshot.
    Arrows indicate the preferred direction; bold marks the best score among all seven methods, including ties.
    Average ranks are computed jointly over the seven methods using unrounded scores on all 15 tasks, with ties within $10^{-10}$ assigned mean ranks.}
    \label{tab:alphaevolve-ablation}
    \small
    \setlength{\tabcolsep}{3pt}
    \renewcommand{\arraystretch}{1.1}
    \begin{tabular*}{\linewidth}{@{\extracolsep{\fill}}lc >{\columncolor{aeOurs}}r rrr@{}}
        \toprule
        \multicolumn{6}{l}{\textbf{(a) BO method and ablations}} \\
        \midrule
        Task & & \textbf{\ours{}} & \shortstack{w/o root\\covariance} & Context-only & Posterior mean \\
        \midrule
        Hexagon packing & $\downarrow$ & 3.944824 & 4.000000 & 3.944206 & 4.037085 \\
        Circle packing (square) & $\uparrow$ & 2.631092 & 2.619710 & \textbf{2.633016} & 2.630852 \\
        Circle packing (rectangle) & $\uparrow$ & 2.359120 & 2.364233 & 2.357306 & \textbf{2.364239} \\
        Heilbronn (convex) & $\uparrow$ & \textbf{0.030891} & 0.030872 & 0.030817 & 0.030701 \\
        Heilbronn (triangle) & $\uparrow$ & 0.036413 & 0.036082 & 0.036513 & 0.036374 \\
        Kissing number ($d=11$) & $\uparrow$ & \textbf{394} & 388 & 349 & 380 \\
        \addlinespace[2pt]
        Sums and differences 1 & $\uparrow$ & 1.110246 & 1.118775 & \textbf{1.125678} & 1.112391 \\
        Sums and differences 2 & $\uparrow$ & 1.120363 & 1.113774 & \textbf{1.122167} & 1.113046 \\
        \addlinespace[2pt]
        Uncertainty inequality & $\downarrow$ & \textbf{0.352099} & \textbf{0.352099} & \textbf{0.352099} & \textbf{0.352099} \\
        First autocorrelation & $\downarrow$ & \textbf{1.519079} & 1.520947 & 1.519227 & 1.526182 \\
        Third autocorrelation (var.) & $\downarrow$ & 1.485220 & 1.471575 & 1.522194 & \textbf{1.465710} \\
        Third autocorrelation & $\downarrow$ & 1.464716 & 1.466098 & 1.471765 & 1.469785 \\
        Second autocorrelation & $\uparrow$ & 0.890046 & 0.887309 & 0.869092 & \textbf{0.902493} \\
        \addlinespace[2pt]
        Max-to-min distance ratio & $\downarrow$ & 12.903948 & \textbf{12.890436} & 12.891695 & 12.894203 \\
        Minimum overlap & $\downarrow$ & \textbf{0.381114} & 0.382023 & 0.382029 & 0.382141 \\
        \midrule
        Average rank & $\downarrow$ & \textbf{2.93} & 3.53 & 3.40 & 4.07 \\
        \bottomrule
    \end{tabular*}
    \par\vspace{1.2em}
    \begin{tabular*}{\linewidth}{@{\extracolsep{\fill}}lc >{\columncolor{aeOurs}}r rrr@{}}
        \toprule
        \multicolumn{6}{l}{\textbf{(b) Full method and non-BO baselines}} \\
        \midrule
        Task & & \textbf{\ours{}} & MLEvolve & Greedy & Agent-rating \\
        \midrule
        Hexagon packing & $\downarrow$ & 3.944824 & 3.947878 & \textbf{3.940341} & 3.953391 \\
        Circle packing (square) & $\uparrow$ & 2.631092 & 2.611866 & 2.629294 & 2.630106 \\
        Circle packing (rectangle) & $\uparrow$ & 2.359120 & 2.348958 & 2.338491 & 2.356519 \\
        Heilbronn (convex) & $\uparrow$ & \textbf{0.030891} & 0.030802 & 0.030769 & 0.030542 \\
        Heilbronn (triangle) & $\uparrow$ & 0.036413 & \textbf{0.036528} & 0.036454 & 0.036235 \\
        Kissing number ($d=11$) & $\uparrow$ & \textbf{394} & 348 & 383 & 348 \\
        \addlinespace[2pt]
        Sums and differences 1 & $\uparrow$ & 1.110246 & 1.109949 & 1.113723 & 1.122740 \\
        Sums and differences 2 & $\uparrow$ & 1.120363 & 1.118903 & 1.112679 & 1.113825 \\
        \addlinespace[2pt]
        Uncertainty inequality & $\downarrow$ & \textbf{0.352099} & \textbf{0.352099} & \textbf{0.352099} & \textbf{0.352099} \\
        First autocorrelation & $\downarrow$ & \textbf{1.519079} & 1.532056 & 1.544900 & 1.544972 \\
        Third autocorrelation (var.) & $\downarrow$ & 1.485220 & 1.476867 & 1.471381 & 1.510232 \\
        Third autocorrelation & $\downarrow$ & 1.464716 & \textbf{1.461759} & 1.485251 & 1.482754 \\
        Second autocorrelation & $\uparrow$ & 0.890046 & 0.868407 & 0.886555 & 0.882910 \\
        \addlinespace[2pt]
        Max-to-min distance ratio & $\downarrow$ & 12.903948 & 12.890873 & 12.890881 & 12.902929 \\
        Minimum overlap & $\downarrow$ & \textbf{0.381114} & 0.381597 & 0.382622 & 0.382367 \\
        \midrule
        Average rank & $\downarrow$ & \textbf{2.93} & 4.23 & 4.53 & 5.30 \\
        \bottomrule
    \end{tabular*}
\end{table}

\clearpage
\section{Supplementary AutoLab Experiments}
\label{app:autolab}

\paragraph{Experimental setup.}
We extend the allocation comparison to seven tasks from AutoLab~\citep{xu2026autolab}, covering image filtering, relational joins, concurrent key--value storage, attention and Fourier-transform kernels, instruction scheduling, and hashing.
Candidate execution and evaluation use CPUs, and each run receives a 2-hour budget for agent iteration.
All methods use Muse Spark 1.3 and three random seeds (42, 43, and 44).

\paragraph{Methods and reporting.}
We compare \ours{}, MLEvolve with its original MCGS allocation policy, parent-metric-greedy selection, and LLM-guided selection.
LLM-guided selection asks the language model to choose a parent directly from summaries of eligible solutions, their measured performance and refinement histories, and the remaining budget.
Each run is summarized by its best valid verifier reward within the budget, with higher values indicating better performance.
Table~\ref{tab:autolab-three-seed} reports the mean and sample variance across the three seeds; the final row averages the task means with equal weight.

\begin{table}[!htbp]
    \centering
    \caption{\textbf{Supplementary AutoLab results on seven CPU tasks.}
    Each run uses a 2-hour agent-iteration budget.
    Entries are mean (sample variance) of verifier reward across three seeds; higher means are better.
    Bold marks the largest mean per task, including ties.
    The last row reports the equally weighted mean over the seven tasks.}
    \label{tab:autolab-three-seed}
    \small
    \setlength{\tabcolsep}{3pt}
    \renewcommand{\arraystretch}{1.25}
    \newcommand{\autolabscore}[2]{#1\,{\scriptsize(#2)}}
    \begin{tabular*}{\linewidth}{@{\extracolsep{\fill}}l >{\columncolor{aeOurs}}r rrr@{}}
        \toprule
        \textbf{Task} & \textbf{\ours{}} & \textbf{MLEvolve} & \textbf{Greedy} & \textbf{LLM-guided} \\
        \midrule
        Gaussian blur & \autolabscore{0.6246}{0.000162} & \autolabscore{0.6495}{0.001422} & \autolabscore{\textbf{0.6601}}{0.002848} & \autolabscore{0.6548}{0.000083} \\
        Hash join & \autolabscore{\textbf{0.6775}}{0.000026} & \autolabscore{0.6626}{0.000045} & \autolabscore{0.6676}{0.000074} & \autolabscore{0.6733}{0.000186} \\
        Concurrent key--value store & \autolabscore{0.8180}{0.002441} & \autolabscore{\textbf{0.8205}}{0.003372} & \autolabscore{0.7988}{0.008020} & \autolabscore{0.7960}{0.005231} \\
        Flash attention & \autolabscore{\textbf{0.7337}}{0.004179} & \autolabscore{0.7202}{0.000778} & \autolabscore{0.7037}{0.008756} & \autolabscore{0.6603}{0.001205} \\
        FFT (Rust) & \autolabscore{\textbf{0.5847}}{0.000007} & \autolabscore{0.5737}{0.000020} & \autolabscore{0.5629}{0.000158} & \autolabscore{0.5716}{0.000844} \\
        VLIW scheduling & \autolabscore{\textbf{1.0000}}{0.000000} & \autolabscore{\textbf{1.0000}}{0.000000} & \autolabscore{\textbf{1.0000}}{0.000000} & \autolabscore{\textbf{1.0000}}{0.000000} \\
        SHA-256 throughput & \autolabscore{0.1521}{0.000779} & \autolabscore{\textbf{0.1566}}{0.004813} & \autolabscore{0.1133}{0.001267} & \autolabscore{0.1119}{0.000218} \\
        \midrule
        \textbf{Seven-task mean} & \textbf{0.6558} & 0.6547 & 0.6438 & 0.6383 \\
        \bottomrule
    \end{tabular*}
\end{table}

\ours{} obtains the highest seven-task mean of 0.6558, with a small difference from MLEvolve at 0.6547.
It leads on hash join, flash attention, and FFT, while Greedy leads on Gaussian blur and MLEvolve leads on concurrent key--value storage and SHA-256 throughput.
All four methods attain a reward of 1.0000 on VLIW scheduling.
These results support using the same allocation approach to optimize relational joins, attention kernels, and Fourier transforms within a limited experimental budget.

\clearpage
\section{Single-Seed MLE-bench Lite Results}
\label{app:mlebench-single-seed}

The single-seed comparison uses one run per method and task, with a 12-hour cumulative experimental budget, one NVIDIA A100 per run, and Muse Spark 1.3~\citep{musespark132026} with high thinking effort.

Table~\ref{tab:mlebench-single-seed} reports held-out scores and medal attainment on all 22 competitions.
\ours{} achieves the highest \textbf{gold rate of 45.45\%} (10/22), compared with 40.91\% (9/22) for MLEvolve, 36.36\% (8/22) for Greedy, and 31.82\% (7/22) for Agent-rating.
Its \textbf{medal rate of 72.73\%} (16/22) matches Greedy and exceeds the 59.09\% (13/22) attained by both MLEvolve and Agent-rating.
The comparison with Greedy is particularly informative: \ours{} earns two additional gold medals while matching the total number of medal-winning tasks.

\begin{table}[!htbp]
    \centering
    \caption{\textbf{single-seed MLE-bench Lite results on all 22 tasks.}
    Arrows indicate the preferred direction; bold marks the best score among the compared methods, including ties.
    Superscripts G, S, and B denote gold, silver, and bronze medals, respectively.
    The last row reports gold rate / medal rate (\%), both with denominator 22.}
    \label{tab:mlebench-single-seed}
    \small
    \renewcommand{\arraystretch}{1.16}
    \setlength{\tabcolsep}{4pt}
    \newcommand{\mlemedal}[2]{\ensuremath{#1^{\makebox[0.7em][l]{\scriptsize\ensuremath{\mathrm{#2}}}}}}
    \resizebox{0.88\linewidth}{!}{\begin{tabular}{lc >{\columncolor{mleOurs}}r rrr}
        \toprule
        \textbf{Task} & $\uparrow\!/\!\downarrow$ &
        \cellcolor{mleOursHead}\textbf{\ours{}} & \textbf{MLEvolve} &
        \shortstack[r]{\textbf{Greedy}} &
        \shortstack[r]{\textbf{Agent-rating}} \\
        \midrule
        Aerial Cactus Identification & $\uparrow$ & \mlemedal{\textbf{1.00000}}{G} & \mlemedal{\textbf{1.00000}}{G} & \mlemedal{\textbf{1.00000}}{G} & \mlemedal{0.99999}{} \\
        APTOS 2019 Blindness & $\uparrow$ & \mlemedal{0.91235}{} & \mlemedal{\textbf{0.93403}}{G} & \mlemedal{0.91445}{} & \mlemedal{0.91434}{} \\
        Denoising Dirty Documents & $\downarrow$ & \mlemedal{0.00852}{G} & \mlemedal{\textbf{0.00764}}{G} & \mlemedal{0.00908}{G} & \mlemedal{0.01315}{G} \\
        Insult Detection & $\uparrow$ & \mlemedal{0.95293}{G} & \mlemedal{0.95192}{G} & \mlemedal{0.94312}{G} & \mlemedal{\textbf{0.95486}}{G} \\
        Dog Breed Identification & $\downarrow$ & \mlemedal{\textbf{0.24181}}{} & \mlemedal{0.38144}{} & \mlemedal{0.33517}{} & \mlemedal{0.24642}{} \\
        Dogs vs. Cats & $\downarrow$ & \mlemedal{0.00347}{G} & \mlemedal{0.02268}{G} & \mlemedal{0.00407}{G} & \mlemedal{\textbf{0.00281}}{G} \\
        Histopathologic Cancer & $\uparrow$ & \mlemedal{\textbf{0.99769}}{G} & \mlemedal{0.99388}{G} & \mlemedal{0.99739}{G} & \mlemedal{0.99751}{G} \\
        Jigsaw Toxic Comments & $\uparrow$ & \mlemedal{\textbf{0.98760}}{G} & \mlemedal{0.98480}{} & \mlemedal{0.98750}{G} & \mlemedal{0.98728}{S} \\
        Leaf Classification & $\downarrow$ & \mlemedal{0.00006}{S} & \mlemedal{0.02072}{} & \mlemedal{0.00621}{S} & \mlemedal{\textbf{0.00002}}{S} \\
        MLSP 2013 Birds & $\uparrow$ & \mlemedal{\textbf{0.91801}}{S} & \mlemedal{0.91108}{S} & \mlemedal{0.91007}{S} & \mlemedal{0.89833}{B} \\
        NYC Taxi Fare Prediction & $\downarrow$ & \mlemedal{8.24182}{} & \mlemedal{8.24728}{} & \mlemedal{\textbf{4.53096}}{} & \mlemedal{5.76179}{} \\
        NOMAD 2018 Conductors & $\downarrow$ & \mlemedal{0.06086}{S} & \mlemedal{0.06007}{S} & \mlemedal{\textbf{0.05952}}{S} & \mlemedal{0.14025}{} \\
        Plant Pathology 2020 & $\uparrow$ & \mlemedal{\textbf{0.99688}}{G} & \mlemedal{0.99053}{G} & \mlemedal{0.99338}{G} & \mlemedal{0.99284}{G} \\
        Random Acts of Pizza & $\uparrow$ & \mlemedal{0.69301}{B} & \mlemedal{0.61710}{} & \mlemedal{\textbf{0.70345}}{B} & \mlemedal{0.70112}{B} \\
        RANZCR CLiP Catheter/Line & $\uparrow$ & \mlemedal{\textbf{0.88141}}{} & \mlemedal{0.84446}{} & \mlemedal{0.48628}{} & \mlemedal{0.85187}{} \\
        SIIM--ISIC Melanoma & $\uparrow$ & \mlemedal{\textbf{0.91188}}{} & \mlemedal{0.88367}{} & \mlemedal{0.88904}{} & \mlemedal{0.86010}{} \\
        Spooky Author Identification & $\downarrow$ & \mlemedal{0.23751}{S} & \mlemedal{0.27523}{B} & \mlemedal{\textbf{0.23542}}{S} & \mlemedal{0.25511}{S} \\
        Tabular Playground (Dec. 2021) & $\uparrow$ & \mlemedal{\textbf{0.96325}}{G} & \mlemedal{0.96297}{G} & \mlemedal{0.96301}{G} & \mlemedal{0.96311}{G} \\
        Tabular Playground (May 2022) & $\uparrow$ & \mlemedal{0.99409}{} & \mlemedal{0.99232}{} & \mlemedal{\textbf{0.99478}}{} & \mlemedal{0.99254}{} \\
        English Text Normalization & $\uparrow$ & \mlemedal{\textbf{0.99796}}{G} & \mlemedal{0.99261}{S} & \mlemedal{0.99242}{S} & \mlemedal{0.99418}{S} \\
        Russian Text Normalization & $\uparrow$ & \mlemedal{\textbf{0.98397}}{S} & \mlemedal{0.89943}{} & \mlemedal{0.98004}{B} & \mlemedal{0.97525}{} \\
        ICML 2013 Whale Challenge & $\uparrow$ & \mlemedal{0.99309}{G} & \mlemedal{0.99258}{G} & \mlemedal{0.98908}{S} & \mlemedal{\textbf{0.99402}}{G} \\
        \midrule
        \rowcolor{mleSummary}
        \textbf{Gold / Medal rate (\%)} & $\uparrow$ &
        \cellcolor{mleOurs} \textbf{45.45} / \textbf{72.73} & 40.91 / 59.09 & 36.36 / \textbf{72.73} & 31.82 / 59.09 \\
        \bottomrule
    \end{tabular}}
\end{table}

\clearpage
\section{Offline Evaluation on AlphaEvolve}
\label{app:alphaevolve-offline}

\subsection{Recorded Expansion Histories}

We evaluate expansion allocation using recorded expansion histories. The replay simulator follows the design of \citet[Section~3]{zheng2026dreamrsi}: a policy observes a recorded expansion outcome only after choosing the corresponding action. These histories combine single-run expansions, counterfactual evaluations, and branch extensions. They cover 45 source graphs from all 15 tasks (seeds 42--44) and contain 13,744 distinct recorded expansion outcomes, comprising 4,401 from single-run expansions, 6,891 from counterfactual evaluations, and 2,452 from branch extensions. Of these, 10,764 have valid scores, 542 are known failures, and 2,438 have unknown quality. The 133 initial draft outcomes are stored separately.

\paragraph{Replay simulator.}
The replay simulator uses 4,401 recorded expansion outcomes from single-run expansions, 2,452 from branch extensions, and 104 from counterfactual evaluations. These 6,957 recorded expansion outcomes span 48 to 370 per graph, with a median of 134. Of these, 6,665 have valid scores, 194 are known failures, and 98 have unknown quality. Within each graph, all policies start from the same valid recorded drafts. An eligible expansion specifies a visible parent, an operation, and any required reference programs that are already visible. Each expansion attempt reveals the next recorded expansion outcome for the chosen action and counts toward the proposal budget. A valid score can improve the incumbent and supplies a signed expansion gain for GP fitting. Each policy conditions on its own revealed history. Stochastic policies use eight algorithm seeds per graph (42--49).

\paragraph{Fixed decision menus.}
The recorded expansion histories include 191 snapshots taken before an allocation decision. We retain 122 snapshots with at least two complete rounds, where every recorded action has a known outcome in each round. These menus contain 1,365 state--action pairs and 2,947 recorded expansion outcomes from complete rounds, including 2,708 with valid scores and 239 known failures. Of the valid recorded expansion outcomes, 248 repeat the action executed in the trajectory and 2,460 repeat alternative actions. The valid outcomes include 892 negative parent-to-child gains. Policies condition on the same recorded expansion history at each menu, and the repeated outcomes are used to score their choices.

\subsection{Evaluation Metrics}

\paragraph{Area under the improvement curve (AUC).}
We orient the verifier scores so that larger values are better. Let $b_r(0)$ be the best initial draft utility in source graph $r$, let $b_{rj}(h)$ be the best observed utility after $h$ proposals in replay simulator run $j$, and let $u_r^\star$ be the best structurally reachable valid utility recorded in that graph. We define $g(u;b)$ as $u-b$ if $u-b>10^{-9}+10^{-6}|b|$, and zero for other known outcomes. The normalization follows Bayesmark's use of task-specific reference points before cross-task aggregation~\citep[Section~3.3]{turner2021bayesmark}. Our reference points are the initial drafts and best reachable recorded utility. The latter is available only to the evaluator. For task $t$, the normalized improvement after $h$ proposals is
\begin{equation*}
    G_t(h)=\frac{\operatorname{mean}_{r\in t}\operatorname{mean}_{j}g(b_{rj}(h);b_r(0))}
    {\operatorname{mean}_{r\in t}g(u_r^\star;b_r(0))}.
\end{equation*}
The AUC at budget $H$ is $100\,H^{-1}\sum_{h=1}^{H}\operatorname{mean}_{t\in\mathcal T_+}G_t(h)$, where $\mathcal T_+$ contains the 14 tasks with positive mean reference improvement. We report AUC at $H=48$, the largest budget reached by every simulator run. In the budget sweep, a simulator run that exhausts its recorded actions carries its last incumbent forward.

\paragraph{Normalized policy value (NPV).}
At a fixed menu $s$, we use the contextual policy-value definition of \citet[Section~2]{dudik2011policy}. Let $q_s(a)$ be the mean positive improvement over the recorded incumbent for expansion $a$ across complete rounds. Known failures contribute zero improvement. For a policy $\pi$, its expected reward and the best empirical reward in the menu are
\begin{equation*}
    V_s^\pi=\sum_{a\in\mathcal A_s}\pi(a\mid s)q_s(a),
    \qquad V_s^\star=\max_{a\in\mathcal A_s}q_s(a).
\end{equation*}
We average both quantities over menus within each graph and then over graphs within each task. NPV is the equal-task mean of the resulting policy-to-reference ratios, expressed as a percentage over the 12 tasks with positive references. For Thompson sampling, we estimate the action probabilities of the single-draw rule with 4,096 draws from the fixed posterior. 

\subsection{External Baseline Comparison}

\ours{} uses the full GP and joint Thompson sampling with the AlphaEvolve settings in Appendix~\ref{app:experimental-protocol}. Greedy and Agent-rating use the rules in Section~\ref{sec:setup}, and Random samples uniformly among eligible actions. MCGS is the offline adaptation of MLEvolve's progressive UCT and Top-$k$ policy, with progress measured by proposal count~\citep{du2026mlevolve}.

\begin{table}[!htbp]
    \centering
    \caption{\textbf{Offline comparison with external allocation baselines.} AUC uses a budget of 48 ordinary proposals. NPV uses the fixed decision menus. Higher values are better.}
    \label{tab:alphaevolve-offline-baselines}
    \small
    \begin{tabular}{lrr}
        \toprule
        Method & AUC (\%) & NPV (\%) \\
        \midrule
        \rowcolor{aeOurs}
        \textbf{\ours{} (joint TS)} & \textbf{63.39} & \textbf{61.19} \\
        Greedy & 61.47 & 53.22 \\
        MCGS (offline adapter) & 57.85 & 34.27 \\
        Random & 56.97 & 49.45 \\
        Agent-rating & 58.35 & 53.90 \\
        \bottomrule
    \end{tabular}
\end{table}

In Table~\ref{tab:alphaevolve-offline-baselines}, \ours{} attains the highest AUC and NPV. Figure~\ref{fig:alphaevolve-offline-npv} shows the fixed-menu comparison.

\begin{figure}[!htbp]
    \centering
    \includegraphics[width=0.72\linewidth]{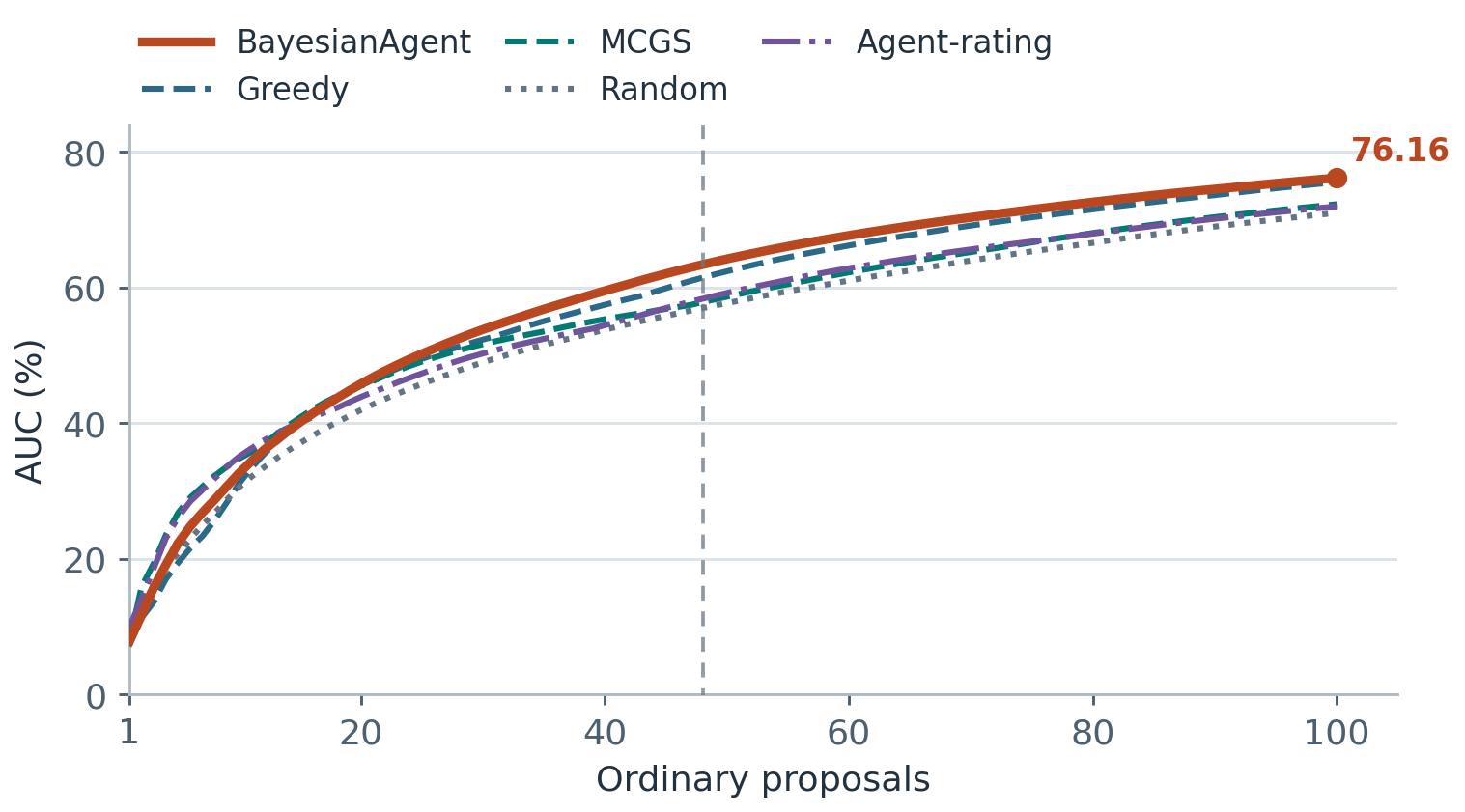}
    \caption{\textbf{Replay AUC up to 100 ordinary proposals.} The vertical dashed line marks $H=48$.}
    \label{fig:alphaevolve-offline-auc-sweep}
\end{figure}

\begin{figure}[!htbp]
    \centering
    \caption{\textbf{AUC differences from the external baselines.}}
    \label{fig:alphaevolve-offline-auc-differences}
    \includegraphics[width=0.8\linewidth]{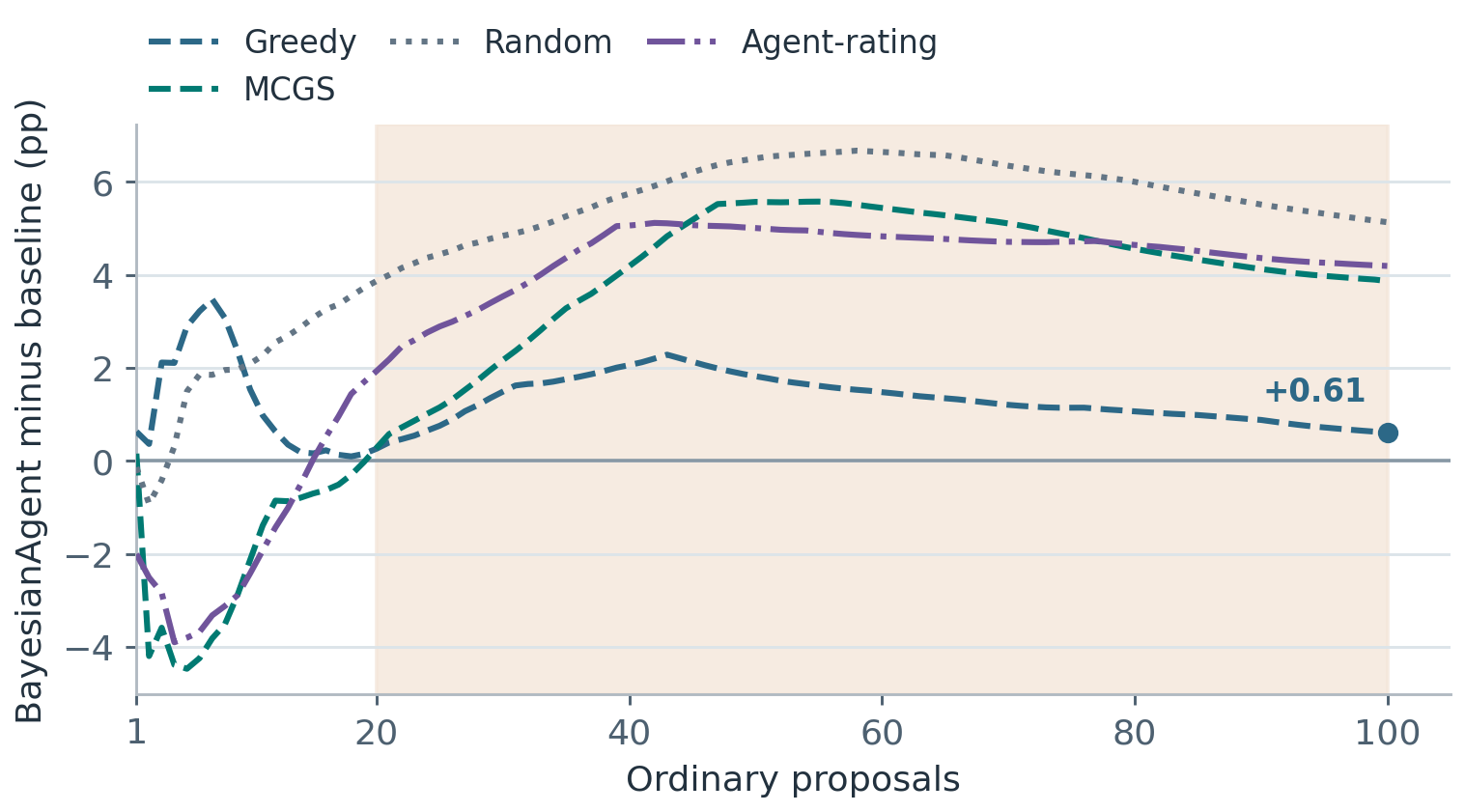}
\end{figure}

Figures~\ref{fig:alphaevolve-offline-auc-sweep} and~\ref{fig:alphaevolve-offline-auc-differences} show how AUC varies with proposal count. The shaded ranges in Figure~\ref{fig:alphaevolve-offline-auc-differences} mark budgets at which \ours{} leads every baseline, including all budgets from 20 through 100.

\FloatBarrier
\subsection{Acquisition and GP Ablations}

We apply the acquisition and GP controls from Section~\ref{sec:ablations} to the same recorded expansion histories. On fixed menus, the acquisition rules share the same fitted GP. Independent-TS preserves the means and variances of its posterior marginals and removes the off-diagonal covariances only for the draw. In the replay simulator, each variant fits to its own revealed history using the same fitting procedure. The GP component controls retain joint Thompson sampling. The zero-mean full-kernel variant sets $\mu_\theta=0$ and retains the rating covariance. The variant w/o LLM-potential terms removes both the rating mean and covariance.

\begin{table}[!htbp]
    \centering
    \caption{\textbf{Offline acquisition and GP controls.} AUC uses each variant's revealed history in the replay simulator. NPV uses the common recorded expansion history at each fixed menu. Bold denotes the full method.}
    \label{tab:alphaevolve-offline-ablations}
    \small
    \begin{tabular}{llrr}
        \toprule
        Control & Variant & AUC (\%) & NPV (\%) \\
        \midrule
        \rowcolor{aeOurs}
        Full model & \textbf{\ours{} (joint TS)} & \textbf{63.39} & \textbf{61.19} \\
        \midrule
        Acquisition & Independent-TS & 62.77 & 59.13 \\
                    & Posterior mean & 63.41 & 60.67 \\
                    & GP-UCB ($\mu+\sigma$) & 62.90 & 60.67 \\
        \midrule
        GP component & Zero-mean, full kernel & 63.95 & 57.70 \\
                     & w/o root covariance & 60.61 & 61.02 \\
                     & w/o LLM-potential terms & 63.23 & 57.85 \\
                     & Context-only & 60.22 & 58.14 \\
                     & Root-only & 64.67 & 51.50 \\
        \bottomrule
    \end{tabular}
\end{table}

Posterior-mean selection gives nearly the same AUC (63.41\% versus 63.39\%) and attains 60.67\% NPV. With the same fitted GP on fixed menus, joint sampling achieves higher NPV than Independent-TS, supporting the use of posterior correlations to compare candidate expansions.

In Table~\ref{tab:alphaevolve-offline-ablations}, \ours{} has the highest NPV. Removing the root covariance decreases AUC by 2.78 percentage points and NPV by 0.17 percentage points. Root-only attains the largest AUC (64.67\%) and the lowest NPV (51.50\%). With the full covariance and zero rating mean, AUC rises to 63.95\% and NPV falls to 57.70\%. The component controls show distinct effects: root covariance helps replay progress, while LLM-potential terms primarily improve choice quality at fixed menus. Taken together, the full model combines the highest fixed-menu NPV with competitive replay AUC, supporting the combined use of root covariance, LLM potential, and joint sampling for both decision quality and search progress.

\subsection{Ranking Ambiguity and Exploration}
\label{app:ranking-ambiguity}

We use the decision-time posterior over expected child scores to measure ranking ambiguity on the fixed menus. Let $\mu_1$ and $\mu_2$ be the two highest posterior means and let $\Sigma_{ij}$ denote the corresponding posterior covariance entries. The standardized score gap is
\begin{equation*}
    z=\frac{\mu_1-\mu_2}{\sqrt{\Sigma_{11}+\Sigma_{22}-2\Sigma_{12}}}.
\end{equation*}
A multi-candidate menu is ambiguous when $z\leq1$ and clear-ranking when $z>1$. The denominator accounts for uncertainty in the difference between the scores. For each policy, the departure probability is one minus the probability assigned to the posterior-mean choice. We compute action values as $q_s(a)/\kappa$, so known failures contribute zero and value differences are in normalized gain units. We aggregate value differences with equal task weights.

\begin{table}[!htbp]
    \centering
    \caption{\textbf{Ranking ambiguity on 122 fixed AlphaEvolve menus.} Value differences compare Joint TS with posterior-mean selection in normalized gain units.}
    \label{tab:alphaevolve-ranking-ambiguity}
    \small
    \begin{tabular}{lrrr}
        \toprule
        Regime & Menus (share) & TS departure & TS value difference \\
        \midrule
        Ambiguous & 52 (42.62\%) & 56.17\% & $+0.02707$ \\
        Clear-ranking & 57 (46.72\%) & 8.50\% & $-0.000675$ \\
        Single candidate & 13 (10.66\%) & 0\% & $0$ \\
        \bottomrule
    \end{tabular}
\end{table}

Among multi-candidate menus, 47.71\% are ambiguous and 52.29\% have clear rankings. Joint TS departs more often in ambiguous menus and retains the posterior-mean choice with 91.50\% probability in clear-ranking menus. The within-task difference in value gains between the two regimes is $+0.0277$, an exploratory estimate of how the benefit varies with ranking ambiguity. In MLE-bench Lite, the corresponding departure probabilities are 52.08\% and 20.89\%. The MLE-bench Lite comparison covers choice probabilities only.

\paragraph{Effect of posterior correlations.}
On the same 57 clear-ranking menus, Joint TS and Independent-TS depart from the posterior-mean choice with probabilities of 8.50\% and 22.86\%, respectively. Their probabilities of selecting an action with lower empirical value than the posterior-mean choice are 0.19\% and 1.86\%. Relative to posterior-mean selection, their value differences are $-0.000675$ and $-0.001352$, giving Joint TS a paired advantage of $+0.00068$ over Independent-TS. Positive correlations allow sampled scores to move together, making some changes in rank less likely. Posterior-mean selection has the highest estimated value on these clear-ranking menus.

\paragraph{A nearly tied kissing-number decision.}
On a frozen menu for the 11-dimensional kissing-number task at seed 44, the incumbent score is 224. The two leading actions have posterior means of 222.3629 and 222.3605, and Joint TS assigns them selection probabilities of 50.05\% and 49.95\%, respectively. Three executions of the first action score 220, 221, and 220. The second action fails once and scores 318 and 252 in the other executions, improving the incumbent by 94 and 28. Its empirical mean positive improvement is 40.67, compared with zero for the first action. This single decision illustrates the upside and failure risk of exploring a nearly tied alternative.

\end{document}